%% file: main.tex
\documentclass[11pt,a4paper,onecolumn]{google}
\usepackage[authoryear,round,sort]{natbib}
\input{preamble}
\usepackage{tikz}
\usepackage[breaklinks,colorlinks]{hyperref}
\usepackage{cleveref}
\usepackage{axel_preprint}

\title{AXEL: Axial Attention with Centered Linear Compensation for Efficient Video Diffusion}
\author[1,*]{Junbo~Niu}
\author[1,*]{Zhongyue~Shi}
\author[1,*]{Pengyiang~Liu}
\author[1]{Yifei~Xia}
\author[3]{Jiepeng~Zhou}
\author[1]{Bohan~Zeng}
\author[2]{Jinhao~Zhang}
\author[2,\textdagger]{Penghao~Zhao}
\author[2]{Yuanbo~Peng}
\author[2]{Key~Zhang}
\author[1,\correspondingmark]{Wentao~Zhang}

\affil[1]{Peking University}
\affil[2]{Hunyuan Team, Tencent}
\makeatletter
\def\AB@affilsep{\protect\\\protect\Affilfont}
\makeatother
\affil[3]{\mbox{The Hong Kong University of Science and Technology}}
\authoremails{%
  \href{mailto:wentao.zhang@pku.edu.cn}{\nolinkurl{wentao.zhang@pku.edu.cn}},\quad
  \href{mailto:jbniu25@stu.pku.edu.cn}{\nolinkurl{jbniu25@stu.pku.edu.cn}}}
\hypersetup{pdfauthor={Junbo Niu, Zhongyue Shi, Pengyiang Liu, Yifei Xia, Jiepeng Zhou, Bohan Zeng, Jinhao Zhang, Penghao Zhao, Yuanbo Peng, Key Zhang, Wentao Zhang}}

\begin{document}
\maketitle

\input{sec/0_abstract}

\begingroup
\setlength{\parskip}{0pt}
\setlength{\intextsep}{8pt}
\begin{figure}[H]
    \centering
    \captionsetup{skip=5pt,font=footnotesize}
    \includegraphics[width=\linewidth]{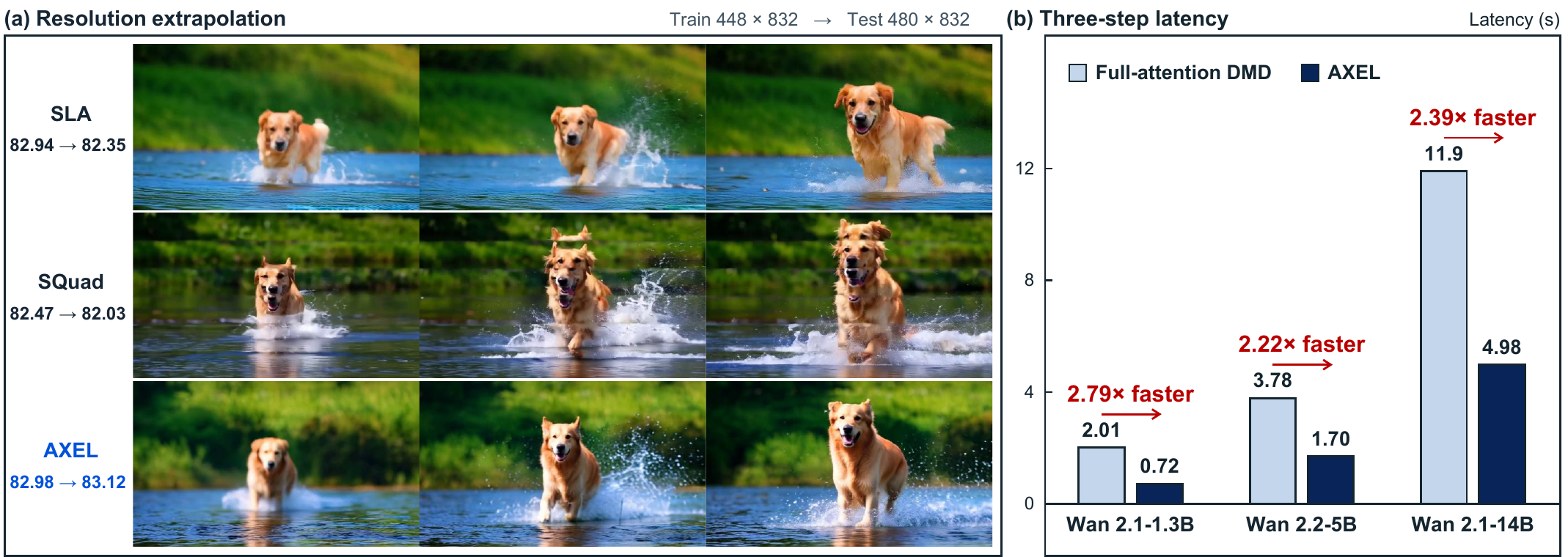}
    \caption{\textbf{Stability under resolution extrapolation and three-step inference latency.} \textbf{(a)} Each row shows three uniformly sampled frames from a Wan~2.1-1.3B video generated with SLA, SQuad, or AXEL at $480\times832$ after training at $448\times832$. The numbers below each method name report VBench Total scores at the training and test resolutions, respectively. \textbf{(b)} Three-step inference latency of full-attention DMD and AXEL on a single NVIDIA H800 GPU under the settings in Table~\ref{tab:main_comparison}. AXEL achieves a $2.22\times$--$2.79\times$ speedup over full-attention DMD across three model scales.}
    \label{fig:qualitative_comparison}
\end{figure}
\endgroup

\input{sec/1_intro}
\input{sec/2_related_work}

\input{sec/3_method}

\input{sec/4_experiments}
\input{sec/5_conclusion}\par
{
    \footnotesize
    \bibliographystyle{abbrvnat}
    \bibliography{main}
}

\input{sec/X_suppl_arxiv_stitched}

\end{document}

%% file: preamble.tex
\usepackage{bm}
\usepackage{tabularray}
\usepackage{array}
\usepackage{colortbl}
\usepackage{float}
\usepackage{algorithm}
\usepackage{algpseudocode}


%% file: sec/0_abstract.tex
\begin{abstract}
Sparse attention reduces diffusion latency in long-sequence generation, but existing methods often cannot achieve very high sparsity at practical video sequence lengths, while their computational cost still scales quadratically. Some approaches further reduce computation by restricting attention to local windows, but the resulting artificial boundaries introduce visible grid-like artifacts and substantially degrade generation quality under resolution extrapolation. In this paper, we present \textbf{\textup{AXEL}}, a lightweight dual-branch attention mechanism that achieves near-linear computational cost while preserving the generation quality and resolution extrapolation capability of full softmax attention. Its WHT branch factorizes three-dimensional self-attention into sequential one-dimensional softmax attention along the width, height, and temporal axes for video-wide information propagation, while a parallel Centered Linear branch provides direct low-rank global interactions to compensate for the expressiveness constraints of axial factorization. Additionally, to overcome the quality limitations of few-step models obtained by directly applying DMD after SFT, we introduce \textbf{Short-Rollout Distillation (\textup{SRD})}, which aligns student and teacher denoising predictions at states visited during short student rollouts. This low-cost intermediate stage provides a stronger initialization for DMD and improves final generation quality. Finally, \textbf{\textup{AXEL}} achieves up to a \(92\times\) end-to-end denoising speedup over the 50-step dense-attention baseline while preserving generation quality and resolution extrapolation capability, and can denoise a Wan~2.1-14B-480p video in under \(5\,\mathrm{s}\) on a single H800 GPU.
\end{abstract}

%% file: sec/1_intro.tex
\section{Introduction}
\label{sec:intro}

Video diffusion transformers~\citep{dit2023} have become a core architecture for high-quality text-to-video and image-to-video generation~\citep{wan2025,hunyuanvideo2024,cogvideox2024,opensora2025}. However, as video resolution and duration increase, the computational cost of self-attention grows quadratically with sequence length, becoming a major inference bottleneck. Sparse attention offers a natural remedy~\citep{zhang2026faster,svg2025,adaspa2025}, as attention often concentrates on a small subset of token interactions. Yet aggressive sparsity often leads to a loss of global context and degrades generation quality.

Hybrid sparse-linear attention~\citep{sla2025,sla2026,salad2026} uses a low-rank global branch to compensate for discarded interactions, allowing the sparse branch to retain fewer token pairs. However, these methods still cannot achieve very high sparsity at moderate video sequence lengths. Another class of methods restricts attention to fixed local spatiotemporal windows~\citep{sta2025,squad2026}, achieving very low or even linear computational complexity. However, window boundaries block direct cross-window interactions, disrupting texture continuity and producing grid-like artifacts; these methods also exhibit substantial quality degradation under resolution extrapolation (Fig.~\ref{fig:qualitative_comparison}). This paper therefore asks: can an attention mechanism achieve near-linear computational cost while preserving the generation quality and resolution extrapolation capability of pretrained video diffusion models?

To address this challenge, we introduce \textbf{\textsc{AXEL}}, a lightweight dual-branch attention mechanism for pretrained video diffusion models that substantially reduces attention computation while preserving generation quality and extrapolation capability. \textsc{AXEL} sequentially applies Softmax attention along the native width, height, and temporal axes of video latents, while a parallel Centered Linear branch provides direct low-rank global interactions. We further introduce \textbf{Short-Rollout Distillation (\textsc{SRD})}, which aligns student and teacher velocity predictions at states visited during short student rollouts, providing a stronger initialization for subsequent Distribution Matching Distillation (DMD)~\citep{dmd2023,dmd22024} at low training cost.

Specifically, WHT sequentially applies full axial softmax attention along the width, height, and temporal axes. All three stages reuse the original $Q$ and $K$, while the output of each stage serves as the value input to the next. This construction enables any pair of video tokens to communicate through axial paths, but their effective interaction weight is factorized into the product of three axial weights, limiting its expressiveness. Since both full attention and WHT are row-normalized, their difference has zero row sum. Motivated by this property, the parallel Centered Linear branch centers the keys over all video tokens and constructs a low-rank global correction satisfying the same zero-row-sum constraint, providing each query with direct global interactions beyond the axial paths. Together, the two branches reduce the attention complexity from $\mathcal{O}(N^2d)$ to a near-linear $\mathcal{O}\!\left(Nd(W+H+T+d)\right)$.

However, flow-matching~\citep{flowmatching2023} SFT alone cannot fully recover generation quality. SFT supervises noised real-data states, whereas inference recursively visits student-generated states, causing prediction errors to accumulate along the sampling trajectory. Directly applying DMD after SFT still yields a few-step generator with limited generation quality. The effectiveness of DMD depends on the student's initial distribution: when it differs substantially from the teacher distribution, subsequent distillation alone may struggle to fully bridge this gap~\citep{distillalign2026}. To this end, we introduce \textbf{\textsc{SRD}}, a lightweight transition stage between SFT and DMD. Starting from randomly noised training samples, this stage performs one to three gradient-free student rollout steps and queries the teacher only at the endpoint and one randomly selected predecessor state. By aligning student and teacher velocity predictions at these states, \textbf{\textsc{SRD}} promotes distributional alignment at low training cost, provides a stronger initialization for subsequent DMD, and improves the generation quality of the final few-step model.

In summary, our main contributions are as follows:
\begin{itemize}
    \item We propose \textbf{\textsc{AXEL}}, a lightweight dual-branch attention mechanism for pretrained video diffusion models. It combines sequential softmax attention along the width, height, and temporal axes with Centered Linear global compensation, substantially reducing attention computation while preserving generation quality and resolution extrapolation.

    \item We propose \textbf{\textsc{SRD}}, which aligns student and teacher velocity predictions at student-visited states through short student rollouts and two-point teacher supervision, providing an effective low-cost transition from SFT to DMD and improving the generation quality of the final few-step model.

    \item Across three Wan~2.1 and Wan~2.2 models of different scales, \textbf{\textsc{AXEL}} achieves a $2.22\text{--}2.79\times$ speedup over the three-step dense DMD baseline and outperforms existing efficient-attention methods on VBench. The final Wan~2.1-14B-480p model completes video denoising in under $5$ seconds on a single H800 GPU and maintains stable generation quality at unseen resolutions without additional fine-tuning.
\end{itemize}

%% file: sec/2_related_work.tex
\section{Related Work}
\label{sec:related_work}

\paragraph{Video Diffusion Models.}
Diffusion Transformers (DiTs)~\citep{dit2023} have become a common backbone for video diffusion models, enabling joint modeling of spatial content and temporal dynamics. Recent systems, including HunyuanVideo, Wan2.1, MiniMax-H3, and Seedance 2.0, demonstrate their effectiveness for large-scale video generation~\citep{hunyuanvideo2024,wan2025,minimax2026h3,seedance2026}. However, higher resolutions and longer durations substantially increase the number of video tokens. The resulting quadratic attention cost makes long-sequence processing a major bottleneck in video generation.

\paragraph{Efficient Attention.}
Linear attention reduces the cost of global aggregation and has been used both to build efficient video generation backbones and to adapt pretrained video diffusion models~\citep{sanavideo2025,sanavideo2026,linvideo2025,mhla2026}. However, existing approaches often require costly pretraining or retain a subset of full-attention layers during adaptation to balance computational efficiency and generation quality. Sparse attention reduces computation by exactly evaluating only a subset of token interactions. Training-free methods exploit the inherent attention sparsity of pretrained video diffusion models to identify which interactions to retain~\citep{svg2025,adaspa2025,svg22025,calibatt2026,spargeattn2025}. Radial Attention employs spatial windows that shrink with temporal distance~\citep{radial2025}, whereas VSA and VSA2 learn sparse routing policies during training~\citep{zhang2026faster,vsa2026}. BLADE and SparkDiffusion further combine sparse attention with few-step distillation, reducing both per-step computation and the number of sampling steps~\citep{blade2025,spark2026}.

To further reduce computation, hybrid methods combine sparse softmax attention with linear or low-rank global aggregation~\citep{surgery2025,sla2025,sla2026,salad2026,rola2026}. Other approaches mitigate the information loss caused by sparsification by approximating interactions within unselected blocks~\citep{pisa2026,solattn2026,svgear2026,mcsparse2026}. Window attention~\citep{swin2021} reduces computation by restricting interactions to predefined local windows~\citep{walt2024,clear2024,freeswim2025}. STA slides local windows at the block level, creating overlapping attention regions between adjacent query blocks~\citep{sta2025}. BASA shifts window partitions across DiT layers to promote cross-window information propagation~\citep{basa2026}. Sparse Transformers and SQuad extend the communication range by introducing cross-block interactions beyond local windows~\citep{sparse2019,squad2026}. LinGen and LaMamba-Diff further combine window attention with state-space models to capture both local details and long-range dependencies~\citep{lingen2025,lamambadiff2024}.

\paragraph{On-Policy Distillation for Diffusion Models.}
Diffusion distillation is an important approach to improving the quality and efficiency of video generation. Distribution-matching methods train few-step generators by aligning the student with the target distribution~\citep{dmd2023,dmd22024,tdm2025,pdmd2026}. AnyFlow learns flow-map transitions to support different sampling budgets~\citep{anyflow2026}, whereas SMD enables few-step generation through on-policy velocity regression~\citep{smd2026}. Complementarily, multi-step on-policy distillation supervises the student along its own rollout trajectories, transferring teacher capabilities while reducing the mismatch between training and inference~\citep{diffusionopd2026,cfgopd2026,hpsd2026}. DistillAlign further shows that the student's initial mode coverage affects subsequent distribution matching~\citep{distillalign2026}, revealing a close connection between trajectory adaptation and few-step distillation. Motivated by this connection, after replacing the attention mechanism, we first apply Short-Rollout Distillation (\textsc{SRD}) for short-trajectory distillation and then use DMD2 for few-step distribution distillation.

%% file: sec/3_method.tex
\section{Method}
\label{sec:method}

\begin{figure}[t]
    \centering
    \includegraphics[width=\textwidth]{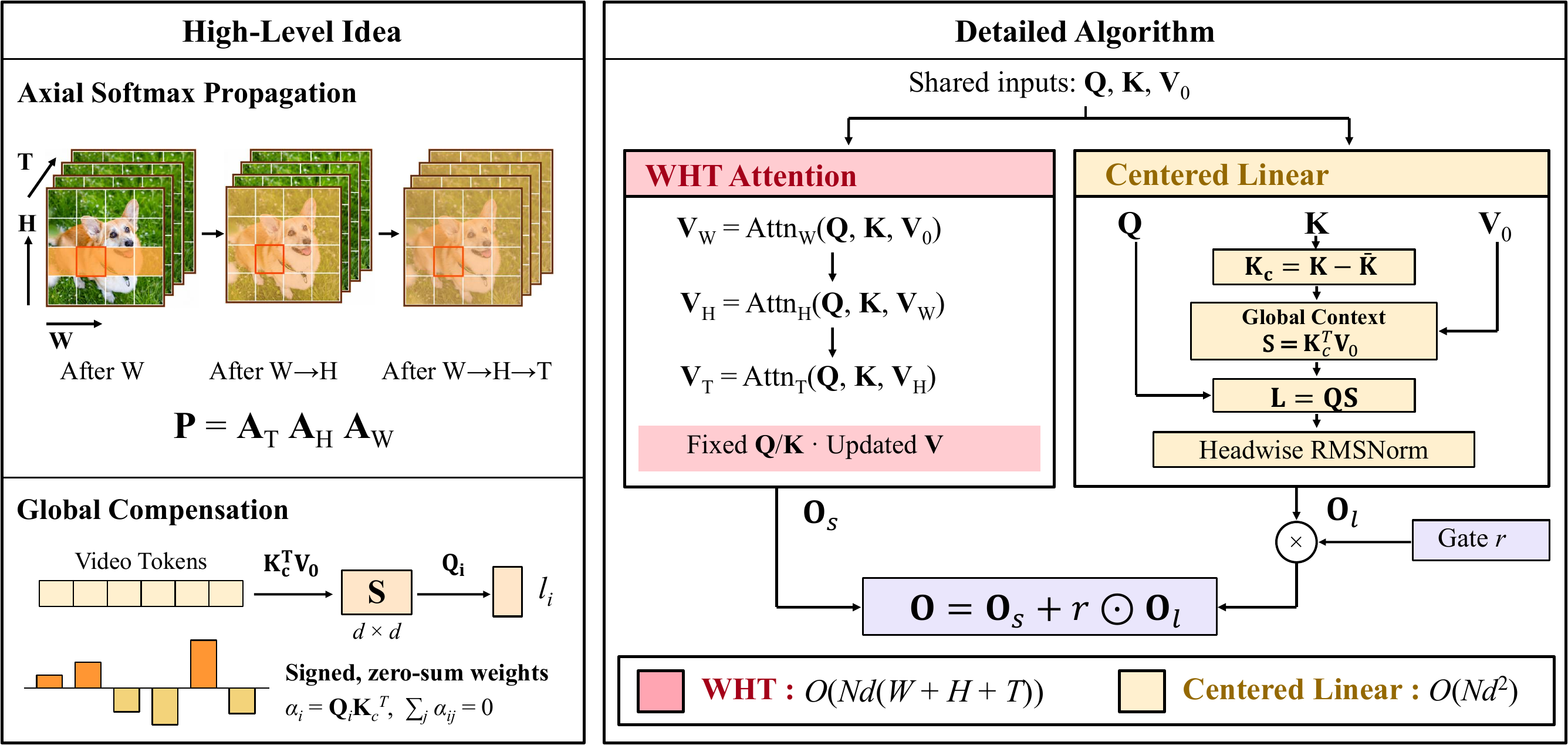}
    \caption{Overview of AXEL. The WHT branch sequentially propagates information along the width, height, and temporal axes, while the parallel Centered Linear branch provides direct global compensation.}
    \label{fig:axel_overview}
\end{figure}

In this work, we propose \textsc{AXEL} (see Fig.~\ref{fig:axel_overview}), a lightweight attention mechanism that combines sequential axial softmax propagation with a parallel Centered Linear compensation branch.

\suppressfloats[t]

\subsection{WHT Axial Propagation}
\label{sec:method_wht}

Given a video latent $\mathbf{X}$ with spatiotemporal shape $T\times H\times W$, we project each latent token into a query, key, and initial value, forming $Q$, $K$, and $V_0$ with the same spatiotemporal organization. Here, $N=THW$ denotes the total number of video tokens, and $d$ denotes the dimension of each attention head. Following the physical structure of the video grid, we index each token by its coordinate $p=(t,h,w)$ and define its axial neighborhoods along the width, height, and temporal dimensions as
\begin{equation}
\begin{aligned}
    \mathcal{N}_W(p)
        &= \{(t,h,\tilde{w}) \mid 1\leq \tilde{w}\leq W\},\\
    \mathcal{N}_H(p)
        &= \{(t,\tilde{h},w) \mid 1\leq \tilde{h}\leq H\},\\
    \mathcal{N}_T(p)
        &= \{(\tilde{t},h,w) \mid 1\leq \tilde{t}\leq T\}.
\end{aligned}
\label{eq:axial_neighborhoods}
\end{equation}

For each axis $a\in\{W,H,T\}$, the axial attention output at token $p$ is computed as
\begin{equation}
    \bigl[\operatorname{Attn}_a(Q,K,V)\bigr]_p
    =
    \operatorname{Softmax}\!\left(
        \frac{q_p K_{\mathcal{N}_a(p)}^\top}{\sqrt{d}}
    \right)
    V_{\mathcal{N}_a(p)},
\label{eq:axial_attention}
\end{equation}
Each axial attention operation propagates information along a single axis, with softmax normalized over all positions on that axis. To aggregate information across the entire video, WHT sequentially applies axial attention along the width, height, and temporal axes:
\begin{equation}
\begin{aligned}
    V_W &= \operatorname{Attn}_W(Q,K,V_0), \\
    V_H &= \operatorname{Attn}_H(Q,K,V_W), \\
    V_T &= \operatorname{Attn}_T(Q,K,V_H).
\end{aligned}
\label{eq:wht_sequence}
\end{equation}
All three stages reuse the original $Q$ and $K$, while the value stream serves as a shared intermediate representation that carries progressively mixed information from one stage to the next.

Let $A_W,A_H,A_T\in\mathbb{R}^{N\times N}$ denote the corresponding axial attention matrices.
The composite propagation is $P=A_TA_HA_W$, with output $V_T=PV_0$.
Any source position can reach any target position through the path
\begin{equation}
\begin{aligned}
    (t',h',w') &\xrightarrow{W} (t',h',w) \\
               &\xrightarrow{H} (t',h,w)
                \xrightarrow{T} (t,h,w).
\end{aligned}
\label{eq:wht_path}
\end{equation}
The effective weight for each source--target pair is the product of the three axial weights along this path.
Thus, WHT enables information propagation across the entire video, but interactions between arbitrary token pairs remain structurally constrained by multiplicative axial factorization.

\subsection{Centered Linear Compensation}
\label{sec:method_linear}

Both full attention and WHT preserve values that are constant across tokens.
For fixed $Q$ and $K$, let $\Delta A=A_{\mathrm{full}}-P$.
Since both attention matrices are row-normalized,
\begin{equation}
    \Delta A\mathbf{1}=\mathbf{0}.
\label{eq:residual_invariance}
\end{equation}
This property motivates a global low-rank compensation branch that satisfies the same zero-row-sum constraint.

We directly reuse the rotary-encoded queries and keys without applying an additional nonlinear kernel feature map. This choice is motivated by the observation in RoLA~\citep{rola2026} that nonlinear feature maps applied after RoPE can disrupt its relative-position structure. We then center the keys over all video tokens and compute the global correction as
\begin{equation}
    K_c=K-\bar{k},
    \qquad
    L=Q\bigl(K_c^\top V_0\bigr).
\label{eq:linear_correction}
\end{equation}
Its implicit weight matrix $M=QK_c^\top$ satisfies
\begin{equation}
    M\mathbf{1}
    =QK_c^\top\mathbf{1}
    =\mathbf{0},
    \qquad
    \operatorname{rank}(M)\leq d.
\end{equation}
Thus, the Linear branch provides a low-rank global correction that follows the zero-row-sum structure of the residual attention.

We normalize the linear correction with RMSNorm and combine the two branches through a learnable channel-wise gate:
\begin{equation}
    O = V_T + r \odot \operatorname{RMSNorm}_{\mathrm{head}}(L).
    \label{eq:attention_output}
\end{equation}
Here, RMSNorm operates over the $d$ channels of each head, and $r\in\mathbb{R}^{G\times d}$ is a learnable gate shared across tokens, where $G$ denotes the number of heads. The gate modulates the contribution of the global correction independently for each head and channel.

Overall, AXEL replaces quadratic all-pairs attention with three exact axial softmax passes and an $\mathcal{O}(Nd^2)$ global correction, resulting in a total complexity of $\mathcal{O}(Nd(W+H+T+d))$, substantially lower than the $\mathcal{O}(N^2d)$ complexity of full attention. The two lightweight branches operate in parallel and jointly model global video context: WHT enables structured full-video propagation, while the linear branch provides direct global compensation.

\begin{figure}[!t]
    \centering
    \includegraphics[width=\textwidth]{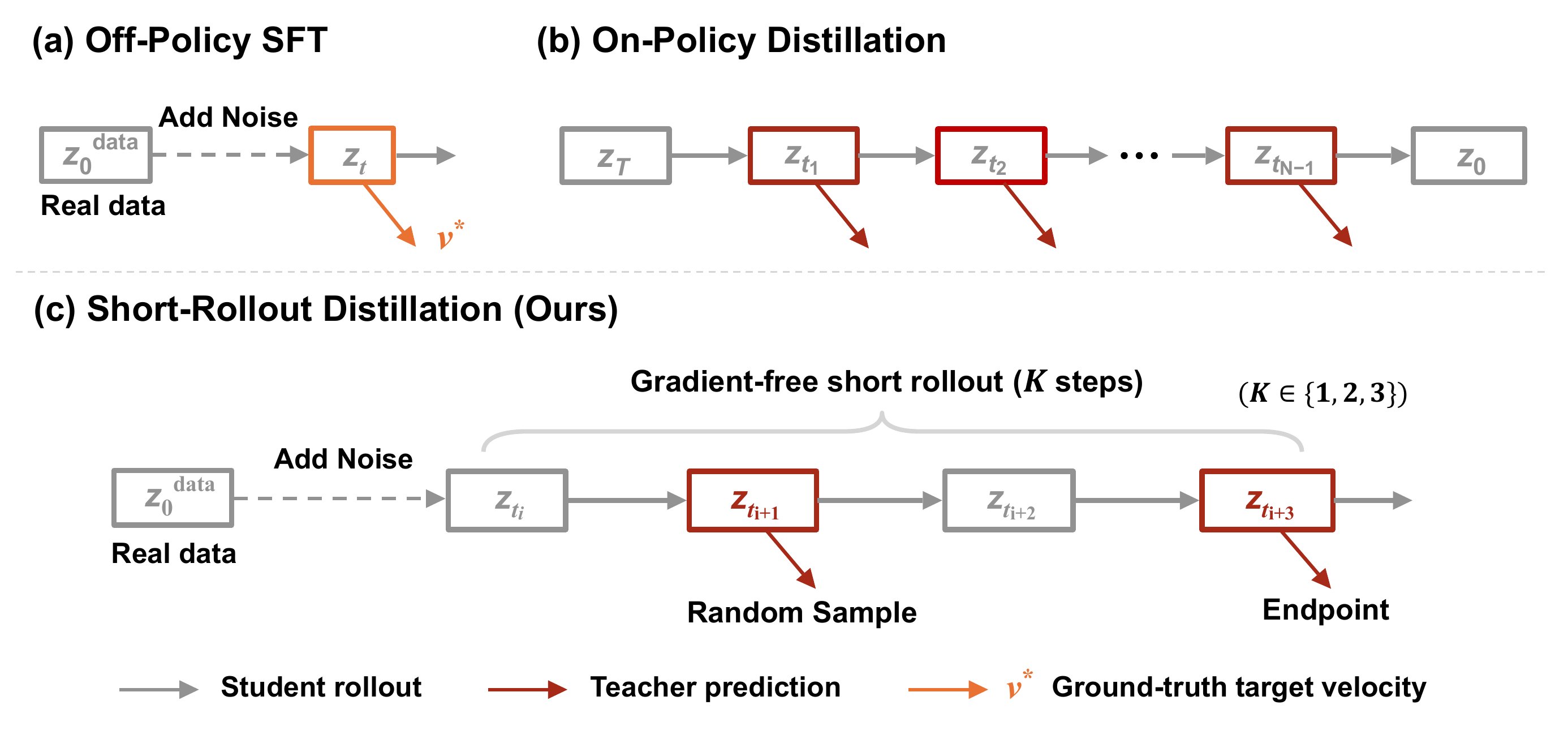}
    \caption{Comparison of training trajectories. SFT supervises individual data-noised states, full-rollout OPD queries the teacher along a long student trajectory, and SRD performs a short gradient-free rollout with teacher supervision at a random predecessor and the endpoint.}
    \label{fig:training_trajectories}
\end{figure}

\subsection{Kernel Implementation}
\label{sec:kernel_implementation}

We implement \textsc{AXEL} inference with FlashAttention-2 (FA2) and custom Triton kernels while preserving the native token layout.

The long, contiguous width-axis sequences use FA2, whereas the shorter height- and temporal-axis sequences use stride-aware Triton kernels that operate directly on $Q$, $K$, and $V$, avoiding explicit layout transformations. For the Centered Linear branch, we fuse the linear readout, RMSNorm, channel scaling, and residual addition with the WHT output into a single Triton kernel, reducing intermediate memory traffic and kernel-launch overhead. Its global statistics are computed on a separate CUDA stream and overlapped with WHT propagation. Further kernel \mbox{implementation} details are provided in the appendix.

\subsection{Training Using AXEL}
\label{sec:training_adaptation}

We adapt the AXEL-based model in three stages. Flow-Matching SFT first adapts the model to the new attention mechanism. SRD then calibrates the model on states visited by its own short trajectories. Finally, we use DMD2 to train a three-step generator.

\subsubsection*{Stage 1: Flow-Matching SFT}
\label{sec:sft}

We determine the per-channel scaling coefficients of the linear branch by least-squares fitting the AXEL outputs to the corresponding full-attention outputs, providing a warm-start initialization for SFT. With this initialized student model $\mathbf{v}_{\theta}$, we fine-tune it under the conditional flow-matching objective~\citep{flowmatching2023}:
\begin{equation}
    \mathcal{L}_{\mathrm{SFT}}
    =
    \mathbb{E}_{t,\mathbf{z}_t,\mathbf{c}}
    \left[
        \left\|
        \mathbf{v}_{\theta}(\mathbf{z}_t,t,\mathbf{c})
        -\mathbf{v}_t^{\star}
        \right\|_2^2
    \right],
\end{equation}
where $\mathbf{v}_t^{\star}$ is the ground-truth velocity target and $\mathbf{c}$ denotes the conditioning signal.

\subsubsection*{Stage 2: Short-Rollout Distillation (SRD)}
\label{sec:srd}

\noindent\textbf{Trajectory Drift.}
SFT learns the ground-truth flow-matching velocity on data-noised real latents. During inference, however, the AXEL model recursively feeds its own generated states into subsequent denoising steps. Consequently, even a small local velocity error can perturb later inputs and accumulate along the sampling trajectory. A low pointwise SFT loss on real-data states therefore does not necessarily guarantee stable multi-step generation.

\noindent\textbf{Challenges.}
Prior work applies DMD after SFT to obtain few-step generators, but its effectiveness depends on the student initialization. DMD struggles to recover missing modes~\citep{distillalign2026}, and a large gap between the initial student and teacher distributions may drive optimization toward a few high-probability modes, limiting generation quality. This suggests that further calibrating the student with teacher supervision before DMD may improve subsequent distillation. On-policy distillation provides a natural approach: it provides teacher supervision along the student's own sampling trajectory to promote alignment between the student and teacher distributions, but full-trajectory multi-step rollouts incur high sampling costs and require numerous teacher queries.

\input{sec/4_main_comparison}

\noindent\textbf{SRD.}
To this end, we introduce Short-Rollout Distillation (SRD), a low-cost approximate on-policy distillation method. Figure~\ref{fig:training_trajectories} illustrates how SRD differs from SFT and full-rollout OPD in the sampled trajectories and supervised states. The SFT-trained AXEL model serves as the student. We first add noise to a real-data latent at a randomly sampled noise level $t$ to obtain $z_{t_i}^{\mathrm{data}}$. Starting from this state, the student performs $K$ gradient-free rollout steps along the default 50-step inference schedule, with $K$ uniformly sampled from $\{1,2,3\}$.

\begin{equation}
\begin{aligned}
    z_{t_{j+1}}^{s}
    &= z_{t_j}^{s}
    + (t_{j+1}-t_j)\,
    \mathbf{v}_{\theta}\!\left(z_{t_j}^{s},t_j\mid\mathbf{c}\right),\\
    &\quad j=i,\ldots,i+K-1,\qquad
    z_{t_i}^{s}:=z_{t_i}^{\mathrm{data}}.
\end{aligned}
\label{eq:srd_rollout}
\end{equation}
By sampling random starting noise levels, SRD covers different stages of the denoising process through short local rollouts, reducing training cost without requiring a full trajectory for each sample.

A frozen full-attention model serves as the teacher, denoted by $\mathbf{v}^{t}$, and provides velocity predictions at the rollout endpoint $t_{i+K}$ and at a predecessor timestep $t_p$, where $p$ is randomly sampled from $\{i,\ldots,i+K-1\}$. The student is then supervised at both states using an equally weighted loss:
\begin{equation}
    \mathcal{L}_{\mathrm{SRD}}
    = \frac{1}{2}\mathbb{E}\Bigg[
    \sum_{j\in\{p,i+K\}}
    \Big\|
    \mathbf{v}_{\theta}\!\left(
        z_{t_j}^{s},t_j\mid\mathbf{c}
    \right) 
    -\operatorname{sg}\!\left[
        \mathbf{v}^{t}\!\left(
            z_{t_j}^{s},t_j\mid\mathbf{c}
        \right)
    \right]
    \Big\|_2^2
    \Bigg].
\label{eq:srd_loss}
\end{equation}
Endpoint supervision calibrates the student's velocity prediction at the end of the short rollout, whereas predecessor supervision constrains prediction errors within the trajectory. For each sample, SRD performs at most three gradient-free student rollout steps and queries the teacher at only two states, promoting alignment between the SFT-trained student and teacher distributions and providing a more effective initialization for subsequent DMD.

\subsubsection*{Stage 3: Three-Step Distribution Matching}
\label{sec:dmd}

Starting from the SRD checkpoint, we further train the model with DMD2 to obtain a three-step generator.

%% file: sec/4_main_comparison.tex
\begin{table}[!t]
    \centering
    \footnotesize
    \definecolor{AXELTableAccent}{HTML}{000000}
    \definecolor{AXELTableRule}{HTML}{000000}
    \definecolor{AXELTableHeader}{HTML}{FFFFFF}
    \definecolor{AXELTableHighlight}{HTML}{E4F2FE}
    \definecolor{AXELTableReference}{HTML}{F2F2F2}
    \definecolor{AXELTableBest}{HTML}{007A3D}
    \caption{Comparison of generation quality and inference efficiency between AXEL and the baselines, including VSA~\citep{zhang2026faster}, SLA~\citep{sla2025}, SQuad~\citep{squad2026}, and STA~\citep{sta2025}. We evaluate Wan~2.1 1.3B and Wan~2.1 14B at resolutions of $448\times832$ and $480\times832$, respectively, both with 81 frames, and Wan~2.2 5B at $704\times1280$ with 121 frames. We report the overall VBench~\citep{vbench2024} score and five selected dimensions. All latencies are measured on a single H800 GPU and reported in seconds. The full attention baseline uses FlashAttention-2, and we apply the same Q/K RMSNorm-RoPE fusion to all methods. Full attention is shaded gray as a reference. Green boldface highlights AXEL entries that are best among the three-step methods within each backbone.}
    \label{tab:main_comparison}
    \begin{tblr}{
        width=\textwidth,
        colspec={Q[c,m,wd=1.35cm] Q[l,m,wd=2.05cm] Q[c,m,wd=0.68cm] X[c,m,.94] X[c,m,.99] X[c,m,1.17] X[c,m,1.02] X[c,m,.94] X[c,m,.94] Q[c,m,wd=1.14cm]},
        colsep=2.7pt,
        rows={rowsep=2.2pt},
        row{1,2}={bg=AXELTableHeader,font=\bfseries},
        cell{3,10,13}{2-10}={fg=black,bg=AXELTableReference},
        cell{9,12,15}{2-10}={bg=AXELTableHighlight},
        cell{9}{4,6,7,8,10}={fg=AXELTableBest,font=\bfseries},
        cell{12}{4-8,10}={fg=AXELTableBest,font=\bfseries},
        cell{15}{4-10}={fg=AXELTableBest,font=\bfseries},
        cell{9,12,15}{2}={fg=AXELTableAccent,font=\bfseries},
        hline{1,16}={1pt,AXELTableAccent},
        hline{2}={4}{0.5pt,AXELTableAccent},
        hline{2}={5-9}{0.5pt,AXELTableAccent},
        hline{2}={10}{0.5pt,AXELTableAccent},
        hline{3}={0.6pt,AXELTableAccent},
        hline{10,13}={0.6pt,AXELTableRule}
    }
        \SetCell[r=2]{c,m} Model
        & \SetCell[r=2]{l,m} Method
        & \SetCell[r=2]{c,m} NFE
        & VBench
        & \SetCell[c=5]{c} VBench dimensions & & & &
        & Latency (s) \\
        & & & Total $\uparrow$
        & {Subject\\consist. $\uparrow$}
        & {Background\\consist. $\uparrow$}
        & {Temporal\\flickering $\uparrow$}
        & {Object\\class $\uparrow$}
        & {Spatial\\relation $\uparrow$}
        & H800 $\downarrow$ \\

        \SetCell[r=7]{c,m} {\textbf{Wan 2.1}\\1.3B}
        & Full  & 100 & 82.60 & 92.46 & 96.93 & 99.63 & 89.24 & 68.86 & 66.2 \\
        & DMD   & 3 & 82.59 & 97.25 & 96.23 & 99.09 & 86.08 & 62.41 & 2.01 \\
        & VSA & 3 & 82.71 & 95.88 & 96.10 & 99.07 & 89.24 & 69.20 & 0.93 \\
        & SLA & 3 & 82.94 & 96.61 & 96.06 & 99.25 & 88.84 & 73.67 & 0.84 \\
        & SQuad & 3 & 82.47 & 97.19 & 96.34 & 99.29 & 86.79 & 66.73 & 0.80 \\
        & STA & 3 & 82.27 & 95.59 & 95.65 & 99.07 & 87.34 & 63.18 & 0.85 \\
        & AXEL~(Ours) & 3 & 82.98 & 96.83 & 96.54 & 99.45 & 89.32 & 70.86 & 0.72 \\

        \SetCell[r=3]{c,m} {\textbf{Wan 2.2}\\5B}
        & Full  & 100 & 83.95 & 95.22 & 97.69 & 99.68 & 87.58 & 80.57 & 126 \\
        & DMD   & 3 & 83.20 & 95.46 & 95.92 & 96.88 & 88.21 & 76.80 & 3.78 \\
        & AXEL~(Ours) & 3 & 83.63 & 96.45 & 97.46 & 99.47 & 89.40 & 74.50 & 1.70 \\

        \SetCell[r=3]{c,m} {\textbf{Wan 2.1}\\14B}
        & Full  & 100 & 83.00 & 95.78 & 97.22 & 99.48 & 90.27 & 73.02 & 399 \\
        & DMD   & 3 & 82.54 & 96.95 & 96.49 & 99.12 & 86.00 & 68.62 & 11.9 \\
        & AXEL~(Ours) & 3 & 83.26 & 97.05 & 96.72 & 99.27 & 90.03 & 76.03 & 4.98 \\
    \end{tblr}
\end{table}

%% file: sec/4_experiments.tex
\section{Experiments}
\label{sec:experiments}

\subsection{Experimental Details}\label{sec:experiment_details}

\noindent\textbf{Implementation.} All experiments were conducted using \textbf{HyForge}, our in-house framework designed for high-performance and flexible multimodal generation. We implement \textsc{AXEL} on three video diffusion models with 50-step sampling: Wan~2.1 1.3B, Wan~2.2 5B, and Wan~2.1 14B~\citep{wan2025}. Wan~2.1 1.3B is trained on 448p videos, Wan~2.1 14B on 480p videos, and Wan~2.2 5B on 720p videos. Training proceeds in three stages. First, SFT is performed for $4\mathrm{K}$ steps on the video training set using $32\times$ H800 GPUs, followed by $2\mathrm{K}$ steps of SRD. Each model is then further trained for $4\mathrm{K}$ steps using DMD2~\citep{dmd22024} on the VidProM prompt dataset~\citep{vidprom2024}. All latency measurements are conducted on a single H800 GPU.

\noindent\textbf{Evaluation.} We evaluate AXEL along three dimensions: generation quality, computational efficiency, and extrapolation stability. Generation quality is measured using VBench~\citep{vbench2024}, while efficiency is evaluated in terms of TFLOPS and end-to-end inference latency. Specifically, we divide the full-attention FLOP count at the same input shape by the measured attention latency and report the result in trillions of operations per second. To evaluate resolution extrapolation, we directly evaluate the distilled model at spatial resolutions different from the training resolution.

\begin{figure}[!t]
\centering
\begin{minipage}[t]{0.47\linewidth}
\vspace{0pt}\captionsetup{hypcap=true,type=figure}
\centering
    \includegraphics[width=0.9\linewidth]{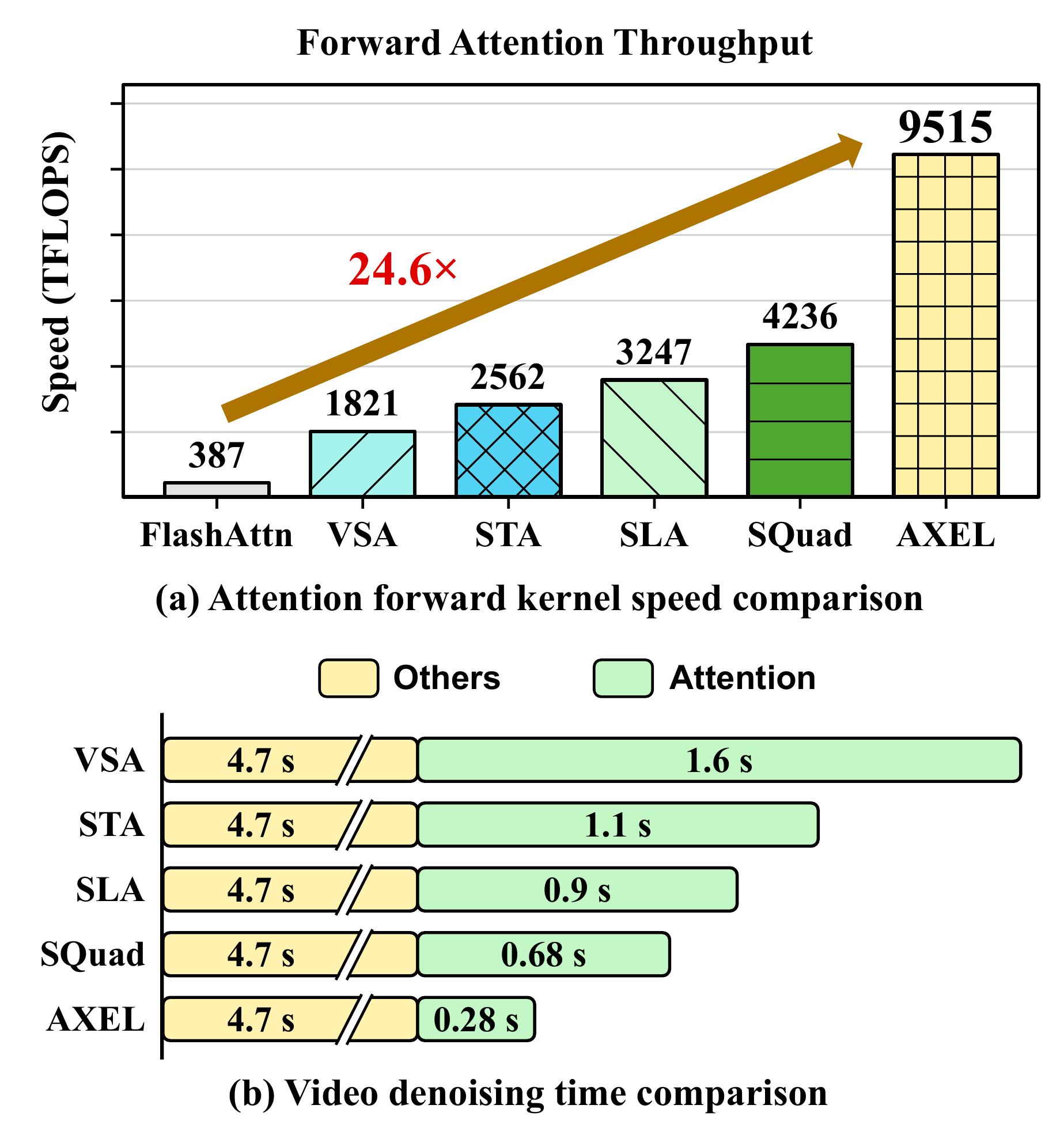}
    \caption{Attention kernel speed and video denoising latency of AXEL and baselines on Wan~2.1-14B-480p using a single H800 GPU. All methods use three-step CFG-free denoising.}
    \label{fig:kernel_performance}
\end{minipage}\hfill
\begin{minipage}[t]{0.50\linewidth}
\vspace{0pt}\captionsetup{hypcap=true,type=table}
\centering
    \footnotesize
    \definecolor{AXELResolutionHighlight}{HTML}{E4F2FE}
    \definecolor{AXELResolutionBest}{HTML}{007A3D}
    \caption{Resolution extrapolation results on Wan~2.1-14B-480p. Both DMD and AXEL are trained on 480p data and evaluated at 448p, 544p, and 720p, with results at the 480p training resolution included for reference. All experiments use three-step CFG-free generation and produce 81-frame videos.}
    \label{tab:resolution_extrapolation}
    \begin{tblr}{
        width=\linewidth,
        colspec={X[l,m,1] X[c,m,2] X[c,m,0.9] X[c,m,1.8] X[c,m,0.9]},
        colsep=2pt,
        rows={rowsep=2.2pt},
        row{1}={font=\bfseries,bg=white},
        row{2,5,8,11}={bg=white,font=\bfseries},
        row{3,6,9,12}={bg=white},
        row{4,7,10,13}={bg=AXELResolutionHighlight},
        cell{4,7,10,13}{2-5}={fg=AXELResolutionBest},
        cell{4,7,10,13}{1}={font=\bfseries},
        hline{1,14}={1pt,black},
        hline{2,5,8,11}={0.6pt,black},
        hline{3,6,9,12}={0.4pt,black}
    }
        Method & {VBench\\Total $\uparrow$} & {Object\\Class $\uparrow$} & {Spatial\\Relationship $\uparrow$} & Color $\uparrow$ \\
        \SetCell[c=5]{c} 448p & & & & \\
        DMD & \mbox{82.17 ($-0.37$)} & 85.28 & 65.13 & 72.16 \\
        AXEL & \mbox{\textbf{83.30} \textcolor{black}{($+0.04$)}} & \textbf{91.30} & \textbf{70.67} & \textbf{81.23} \\
        \SetCell[c=5]{c} {480p (Training Resolution)} & & & & \\
        DMD & \mbox{82.54 ($+0.00$)} & 86.00 & 68.62 & 77.26 \\
        AXEL & \mbox{\textbf{83.26} \textcolor{black}{($+0.00$)}} & \textbf{90.03} & \textbf{76.03} & \textbf{82.47} \\
        \SetCell[c=5]{c} 544p & & & & \\
        DMD & \mbox{82.84 ($+0.30$)} & 87.58 & 71.23 & 75.51 \\
        AXEL & \mbox{\textbf{83.74} \textcolor{black}{($+0.48$)}} & \textbf{89.79} & \textbf{75.59} & \textbf{80.98} \\
        \SetCell[c=5]{c} 720p & & & & \\
        DMD & \mbox{82.11 ($-0.43$)} & 80.30 & 66.82 & 74.57 \\
        AXEL & \mbox{\textbf{82.97} \textcolor{black}{($-0.29$)}} & \textbf{87.03} & \textbf{77.71} & \textbf{81.38} \\
    \end{tblr}
\end{minipage}
\end{figure}

\begin{figure}[!t]
    \centering
    \includegraphics[width=\textwidth]{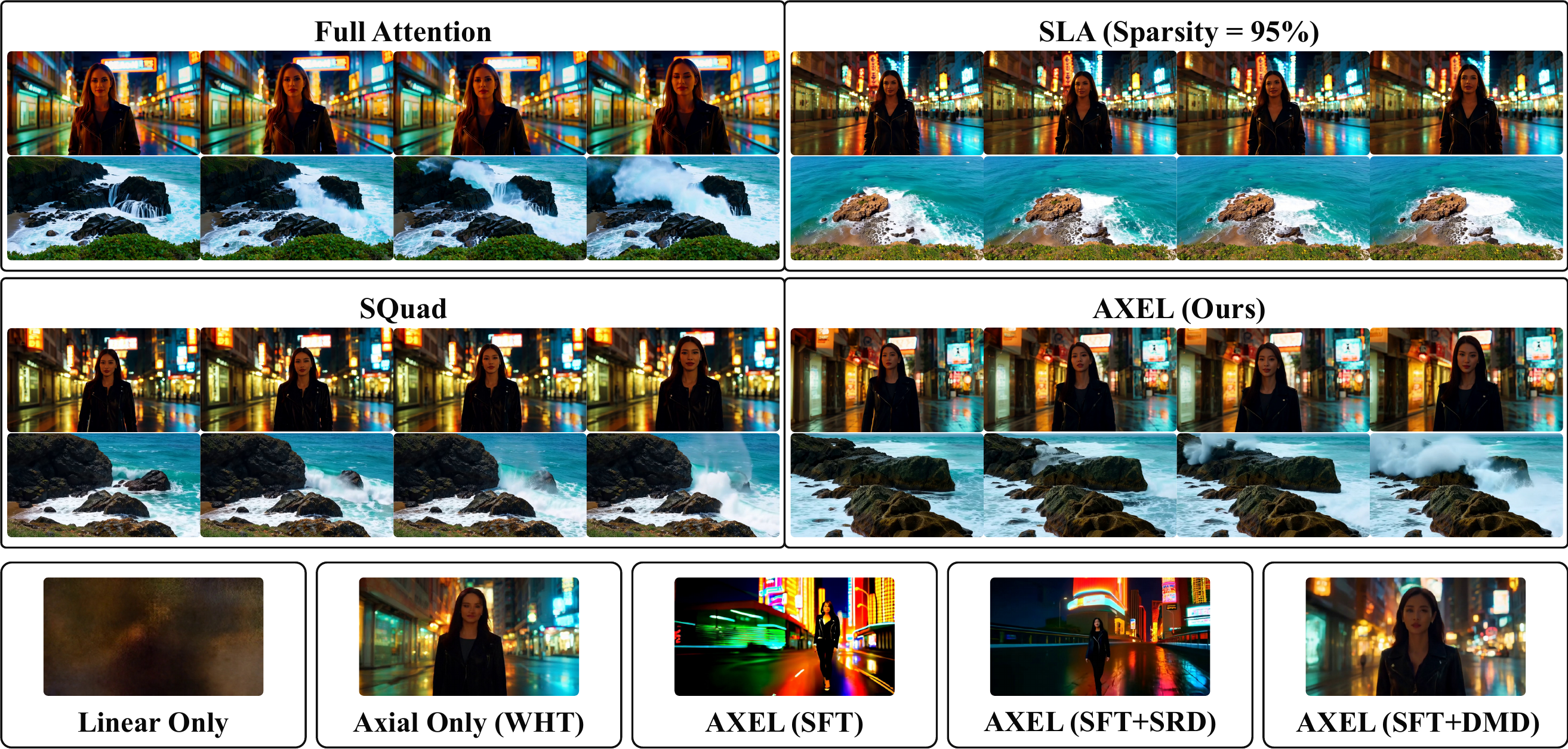}
    \caption{Qualitative comparisons and ablations of \textsc{AXEL}. Top: video generation examples on Wan~2.1-1.3B. Full Attention uses 50 sampling steps, while SLA, SQuad, and \textsc{AXEL} use three steps after the same three-stage training. Bottom: from left to right, Linear Only, Axial Only (WHT), \textsc{AXEL} (SFT only), \textsc{AXEL} (SFT+SRD only), and \textsc{AXEL} (SFT+DMD only), with only one frame shown per prompt. Additional qualitative comparisons are provided in the appendix.}
    \label{fig:attention_qualitative_ablation}
    \par\medskip
\centering
\begin{minipage}[t]{0.485\linewidth}
\vspace{0pt}\captionsetup{hypcap=true,type=table}
\centering
    \caption{Ablation of the attention architecture and axial propagation order on Wan~2.1 1.3B. We adopt axial propagation in WHT order combined with linear compensation (WHT+Linear) as the final \textsc{AXEL} configuration.}
    \label{tab:attention_architecture_ablation}
    \fontsize{8.5}{10.5}\selectfont
    \setlength{\tabcolsep}{1.6pt}
    \begin{tabular*}{\linewidth}{@{\extracolsep{\fill}}lcccc@{}}
        \toprule
        Variant & Axial Order & Total $\uparrow$ & Quality $\uparrow$ & Semantic $\uparrow$ \\
        \midrule
        Linear Only          & --                        & 59.55 & 70.58 & 15.45 \\
        Axial Only           & $W\!\rightarrow\!H\!\rightarrow\!T$ & 79.97 & 82.76 & 68.82 \\
        WTH+Linear           & $W\!\rightarrow\!T\!\rightarrow\!H$ & 82.13 & 85.31 & 69.42 \\
        TWH+Linear           & $T\!\rightarrow\!W\!\rightarrow\!H$ & 81.86 & 84.43 & 71.58 \\
        \rowcolor[HTML]{E4F2FE}
        \textbf{AXEL}  & $\boldsymbol{W\!\rightarrow\!H\!\rightarrow\!T}$ & \textbf{82.98} & \textbf{85.58} & \textbf{72.61} \\
        \bottomrule
    \end{tabular*}
\end{minipage}\hfill
\begin{minipage}[t]{0.485\linewidth}
\vspace{0pt}\captionsetup{hypcap=true,type=table}
\centering
    \caption{Ablation of intermediate-stage training objectives on
Wan~2.1 1.3B, evaluated by the generation quality of the final
three-step models. We adopt SRD as the transition stage between
SFT and DMD2.}
    \label{tab:srd_ablation}\par\vspace{12pt}
    \fontsize{8.5}{10.5}\selectfont
    \setlength{\tabcolsep}{1.6pt}
    \begin{tabular*}{\linewidth}{@{\extracolsep{\fill}}lcccc@{}}
        \toprule
        Intermediate Stage & Steps & Total $\uparrow$ & Quality $\uparrow$ & Semantic $\uparrow$ \\
        \midrule
        None (SFT $\to$ DMD2)    & 0 & 81.77 & 84.77 & 69.75 \\
        Continued SFT            & $2\mathrm{K}$ & 81.78 & 84.56 & 70.67 \\
        ODE Distillation         & $2\mathrm{K}$ & 82.08 & 84.70 & 71.62 \\
        Consistency Distillation & $2\mathrm{K}$ & 81.02 & 83.99 & 69.13 \\
        \rowcolor[HTML]{E4F2FE}
        \textbf{SRD}             & $2\mathrm{K}$ & \textbf{82.98} & \textbf{85.58} & \textbf{72.61} \\
        \bottomrule
    \end{tabular*}
\end{minipage}

\end{figure}

\noindent\textbf{Baselines.} We compare AXEL with the original full-attention models (Full), DMD-distilled original models (DMD), and efficient-attention baselines, including Video Sparse Attention (VSA)~\citep{zhang2026faster} at 90\% sparsity, Sparse-Linear Attention (SLA)~\citep{sla2025} at 95\% sparsity, SQuad~\citep{squad2026}, and Sliding Tile Attention (STA)~\citep{sta2025}. All distilled baselines follow the same three-stage training pipeline as AXEL and are evaluated using three-step CFG-free inference, while the original full-attention models use 50-step sampling. The efficient-attention baselines use their officially released kernels and sparsity settings.

\subsection{Main Results}\label{sec:results}

\noindent\textbf{Quantitative comparison.} Table~\ref{tab:main_comparison} compares the generation quality and inference latency of \textsc{AXEL} and the baselines under the same hardware and generation settings. On the smaller Wan~2.1-1.3B model, \textsc{AXEL} improves both generation quality and inference speed, compared with the five baselines: It achieves the highest VBench score with the lowest latency (0.72 seconds on an H800 GPU, providing a $2.8\times$ speedup over the DMD baseline and a clear latency advantage over the other baselines). This quality-efficiency advantage also extends to larger models: on Wan~2.2-5B and Wan~2.1-14B, \textsc{AXEL} achieves higher overall VBench scores than the corresponding DMD baselines, while providing \(2.22\times\) and \(2.39\times\) speedups, and surpassing the original full-attention models on specific metrics such as subject consistency and spatial relationships. Detailed results across all VBench dimensions are provided in the appendix. Qualitative examples from Wan~2.1-1.3B are shown in Fig.~\ref{fig:attention_qualitative_ablation}.

Figure~\ref{fig:kernel_performance} further compares attention kernel throughput and denoising time on Wan~2.1-14B-480p. AXEL achieves $24.6\times$ the effective throughput of FlashAttention in the forward attention kernel. During three-step CFG-free denoising, AXEL reduces attention computation time to 0.28 seconds, substantially reducing its share of the overall denoising time.

\noindent\textbf{Resolution extrapolation.} To evaluate resolution extrapolation, we directly apply the Wan~2.1 14B model trained on 480p data to \(448\times832\), \(544\times960\), and \(720\times1280\), with 81 frames in all settings. Both DMD and \textsc{AXEL} use three-step sampling without CFG. As shown in Table~\ref{tab:resolution_extrapolation}, \textsc{AXEL} maintains stable quality at 448p and 544p, and despite a slight drop at 720p, it still outperforms DMD in overall VBench and consistently scores higher in object class, spatial relationships, and color. These results show that combining axial propagation with global linear compensation adapts well to spatial-size changes and preserves resolution extrapolation.

\subsection{Ablation Studies}\label{sec:ablation}

We conduct all ablation studies on Wan~2.1 1.3B and evaluate generation quality using VBench. Unless otherwise specified, all experimental settings follow Sec.~\ref{sec:experiment_details}.

\noindent\textbf{Fusing axial propagation and linear compensation.}
To evaluate the effectiveness of combining axial and linear attention, we compare \textsc{AXEL} with the Axial Only and Linear Only variants. As shown in Table~\ref{tab:attention_architecture_ablation}, \textsc{AXEL} achieves the best generation quality, while either branch alone exhibits clear limitations. Axial Only restricts global interactions to factorized axial paths, whereas Linear Only cannot adequately capture structured spatiotemporal relationships in videos. These results demonstrate the effectiveness of combining the two branches.

\noindent\textbf{Axial propagation order.}
We keep the linear branch, model size, and training configuration fixed while varying only the axial propagation order. As shown in Table~\ref{tab:attention_architecture_ablation}, WHT, which performs spatial aggregation before temporal propagation, achieves the best performance among the evaluated orderings. This result supports the spatial-first design: aggregating within-frame spatial information before integrating cross-frame information along the temporal axis may better capture spatiotemporal dependencies in videos.

\noindent\textbf{Effect of SRD.}
\label{sec:ablation_srd}
We compare several intermediate-stage training objectives in Table~\ref{tab:srd_ablation}. All variants start from the same first-stage SFT checkpoint. The baseline proceeds directly to DMD2. The other four variants undergo $2\mathrm{K}$ steps of intermediate training using continued SFT, ODE Distillation, Consistency Distillation (CD), or SRD. Subsequently, all checkpoints undergo the same DMD2 training and are evaluated using three-step sampling.

Among the four intermediate-stage objectives, SRD yields the highest VBench Total, Quality, and Semantic scores after DMD2 training. This indicates that the intermediate training objective affects subsequent few-step distillation: with the same number of training steps, continued SFT, ODE distillation, and CD do not achieve generation quality comparable to SRD. By introducing teacher supervision at states along the student's own short rollout trajectories, SRD promotes distributional alignment between the student and teacher. These results support SRD as an effective transition stage between SFT and DMD2, providing a better initialization for subsequent few-step distillation.

%% file: sec/5_conclusion.tex
\section{Conclusion}
\label{sec:conclusion}

In this work, we introduced \textsc{AXEL}, a lightweight dual-branch attention mechanism for efficient video generation. Its WHT branch performs structured information propagation along the native width, height, and temporal axes, while the parallel Centered Linear branch provides direct low-rank global interactions beyond the factorized axial paths. This design reduces attention computation to near-linear complexity while preserving generation quality and resolution extrapolation capability. We further proposed Short-Rollout Distillation (\textsc{SRD}) as a lightweight transition stage between SFT and DMD. By aligning student and teacher velocity predictions at two states visited during short student rollouts, \textsc{SRD} provides a stronger initialization for subsequent DMD at low training cost and improves the generation quality of the final few-step model. Experiments on Wan~2.1 and Wan~2.2 demonstrate that our approach substantially accelerates video generation while preserving generation quality and resolution extrapolation capability.

%% file: sec/X_suppl_arxiv_stitched.tex
\clearpage
\setlength{\parskip}{0.22\baselineskip}
\setlength{\intextsep}{7pt}
\raggedbottom
\maketitlesupplementary
\setcounter{section}{0}
\setcounter{figure}{5}
\setcounter{table}{4}
\setcounter{equation}{0}
\renewcommand{\thesection}{\Alph{section}}
\renewcommand{\thesubsection}{\thesection.\arabic{subsection}}
\renewcommand{\thefigure}{\arabic{figure}}
\renewcommand{\thetable}{\arabic{table}}
\renewcommand{\theequation}{\Roman{equation}}
\makeatletter
\renewcommand{\theHsection}{supp.\arabic{section}}
\renewcommand{\theHsubsection}{supp.\arabic{section}.\arabic{subsection}}
\renewcommand{\theHequation}{supp.\arabic{equation}}
\renewcommand{\theHalgorithm}{supp.\arabic{algorithm}}
\renewcommand{\theHALG@line}{supp.\arabic{algorithm}.\arabic{ALG@line}}
\makeatother

\newcommand{\tbd}{\textcolor{red}{TBD}}
\newcommand{\tbdcell}{\textcolor{red}{--}}
\newcommand{\placeholderfigure}[2][5.0cm]{%
    \fbox{%
        \begin{minipage}[c][#1][c]{0.96\linewidth}
            \centering
            \textbf{Figure placeholder}\\[0.4em]
            \small #2
        \end{minipage}%
    }%
}
\newcommand{\qualstripplaceholder}[1][1.73cm]{%
    \begingroup
    \setlength{\fboxsep}{0pt}%
    \colorbox{black!4}{%
        \begin{minipage}[c][#1][c]{15.78cm}
            \centering
            \begin{tabular*}{15.75cm}{@{\extracolsep{\fill}}ccccc@{}}
                \scriptsize Frame~1 & \scriptsize Frame~2 & \scriptsize Frame~3
                & \scriptsize Frame~4 & \scriptsize Frame~5
            \end{tabular*}
        \end{minipage}%
    }%
    \endgroup
}
\newcommand{\qualmethodlabel}[1]{%
    \rotatebox[origin=c]{90}{\scriptsize\bfseries #1}%
}
\newcommand{\qualplaceholderthirteenb}{%
    \begin{minipage}{0.98\textwidth}
        \centering
        \setlength{\tabcolsep}{1.2pt}
        \renewcommand{\arraystretch}{1.00}
        \begin{tabular}{@{}c c@{}}
            \qualmethodlabel{Wan~2.1-1.3B}
            & \qualstripplaceholder \\
            \noalign{\vskip 2pt}
            \qualmethodlabel{SLA}
            & \qualstripplaceholder \\
            \noalign{\vskip 2pt}
            \qualmethodlabel{SQuad}
            & \qualstripplaceholder \\
            \noalign{\vskip 2pt}
            \qualmethodlabel{AXEL}
            & \qualstripplaceholder
        \end{tabular}
    \end{minipage}%
}
\newcommand{\qualplaceholderthree}[2][1.73cm]{%
    \begin{minipage}{0.98\textwidth}
        \centering
        \setlength{\tabcolsep}{1.2pt}
        \renewcommand{\arraystretch}{1.00}
        \begin{tabular}{@{}c c@{}}
            \qualmethodlabel{#2}
            & \qualstripplaceholder[#1] \\
            \noalign{\vskip 2pt}
            \qualmethodlabel{DMD}
            & \qualstripplaceholder[#1] \\
            \noalign{\vskip 2pt}
            \qualmethodlabel{AXEL}
            & \qualstripplaceholder[#1]
        \end{tabular}
    \end{minipage}%
}
\newcommand{\qualimagefullplaceholdertwo}[2][1.82cm]{%
    \begin{minipage}{0.98\textwidth}
        \centering
        \setlength{\tabcolsep}{1.2pt}
        \renewcommand{\arraystretch}{1.00}
        \begin{tabular}{@{}>{\centering\arraybackslash}m{0.42cm}@{\hspace{1.2pt}}>{\centering\arraybackslash}m{15.78cm}@{}}
            \qualmethodlabel{Full}
            & \includegraphics[width=15.78cm]{#2} \\
            \noalign{\vskip 2pt}
            \qualmethodlabel{DMD}
            & \qualstripplaceholder[#1] \\
            \noalign{\vskip 2pt}
            \qualmethodlabel{AXEL}
            & \qualstripplaceholder[#1]
        \end{tabular}
    \end{minipage}%
}
\newcommand{\qualimagethree}[3]{%
    \begin{minipage}{0.98\textwidth}
        \centering
        \setlength{\tabcolsep}{1.2pt}
        \renewcommand{\arraystretch}{1.00}
        \begin{tabular}{@{}>{\centering\arraybackslash}m{0.42cm}@{\hspace{1.2pt}}>{\centering\arraybackslash}m{15.78cm}@{}}
            \qualmethodlabel{Full}
            & \includegraphics[width=15.78cm]{#1} \\
            \noalign{\vskip 2pt}
            \qualmethodlabel{DMD}
            & \includegraphics[width=15.78cm]{#2} \\
            \noalign{\vskip 2pt}
            \qualmethodlabel{AXEL}
            & \includegraphics[width=15.78cm]{#3}
        \end{tabular}
    \end{minipage}%
}
\newcommand{\qualimagefour}[4]{%
    \begin{minipage}{0.98\textwidth}
        \centering
        \setlength{\tabcolsep}{1.2pt}
        \renewcommand{\arraystretch}{1.00}
        \begin{tabular}{@{}>{\centering\arraybackslash}m{0.42cm}@{\hspace{1.2pt}}>{\centering\arraybackslash}m{15.78cm}@{}}
            \smash{\rotatebox[origin=c]{90}{\resizebox{1.55cm}{!}{\bfseries Wan~2.1-1.3B}}}
            & \includegraphics[width=15.78cm]{#1} \\
            \noalign{\vskip 2pt}
            \qualmethodlabel{SLA}
            & \includegraphics[width=15.78cm]{#2} \\
            \noalign{\vskip 2pt}
            \qualmethodlabel{SQuad}
            & \includegraphics[width=15.78cm]{#3} \\
            \noalign{\vskip 2pt}
            \qualmethodlabel{AXEL}
            & \includegraphics[width=15.78cm]{#4}
        \end{tabular}
    \end{minipage}%
}
\newcommand{\onepthreecomparison}[3]{%
    \begin{figure}[H]
        \centering
        \qualimagefour
            {figures/supp_13b/#1_fullattn.jpg}
            {figures/supp_13b/#1_sla.jpg}
            {figures/supp_13b/#1_squad.jpg}
            {figures/supp_13b/#1_axel.jpg}
        \caption{Qualitative comparison on Wan~2.1-1.3B for input prompt \emph{#3}.}
        \label{fig:supp_13b_#2}
    \end{figure}%
}
\newcommand{\fivebcomparison}[3]{%
    \begin{figure}[H]
        \centering
        \scalebox{0.90}{%
            \qualimagethree
                {figures/supp_5b/#1_fullattn.jpg}
                {figures/supp_5b/#1_dmd.jpg}
                {figures/supp_5b/#1_axel.jpg}%
        }
        \caption{Qualitative comparison on Wan~2.2-5B for input prompt \emph{#3}.}
        \label{fig:supp_5b_#2}
    \end{figure}%
}
\newcommand{\fourteenbcomparison}[3]{%
    \begin{figure}[H]
        \centering
        \scalebox{0.86}{%
            \qualimagethree
                {figures/supp_14b/#1_fullattn.jpg}
                {figures/supp_14b/#1_dmd.jpg}
                {figures/supp_14b/#1_axel.jpg}%
        }
        \caption{Qualitative comparison on Wan~2.1-14B for input prompt \emph{#3}.}
        \label{fig:supp_14b_#2}
    \end{figure}%
}
\newcommand{\placeholdertable}[2][5.0cm]{%
    \fbox{%
        \begin{minipage}[c][#1][c]{0.96\linewidth}
            \centering
            \textbf{Table placeholder}\\[0.4em]
            \small #2
        \end{minipage}%
    }%
}

This document supplements the main paper as follows:
\begin{itemize}[leftmargin=*,nosep]
    \item Sec.~\ref{sec:supp_impl} gives the training and evaluation details;
    \item Sec.~\ref{sec:supp_algorithms} summarizes the AXEL forward pass and SRD training procedure;
    \item Sec.~\ref{sec:supp_analysis} analyzes centered cross-statistics, resolution behavior, and practical complexity;
    \item Sec.~\ref{sec:supp_kernel} reports the kernel design and efficiency protocol;
    \item Sec.~\ref{sec:supp_quantitative} gives complete fine-grained VBench results;
    \item Sec.~\ref{sec:supp_qualitative} presents additional qualitative comparisons;
    \item Sec.~\ref{sec:supp_resolution_visual} reports quantitative and qualitative resolution-extrapolation results.
\end{itemize}

\section{Training Details and Hyperparameters}
\label{sec:supp_impl}

We evaluate AXEL on Wan~2.1-1.3B, Wan~2.2-5B, and Wan~2.1-14B. All training runs use 32 H800 GPUs.

\paragraph{Initialization.}
We replace the attention module in every Transformer block with AXEL. Before fine-tuning, we use 48 training samples to align each AXEL head with its full-attention counterpart. Let $\mathcal{I}_{48}$ index all token positions from these samples. For head $h$, let $O^{\mathrm{full}}_{i,h}$ be the full-attention output, $V_{T,i,h}$ the WHT output, and $\widehat L_{i,h}=\operatorname{RMSNorm}_{\mathrm{head}}(L_{i,h})$ the Centered Linear output. We initialize the $d$-dimensional channel gate $r_h$ by solving
\begin{equation}
    r_h^{\star}=\underset{r\in\mathbb{R}^{d}}{\arg\min}
    \sum_{i\in\mathcal{I}_{48}}
    \left\|O^{\mathrm{full}}_{i,h}-
    \left(V_{T,i,h}+r\odot\widehat L_{i,h}\right)\right\|_{F}^{2}
    +\epsilon\|r\|_{2}^{2}.
    \label{eq:supp_gate_ls}
\end{equation}
The problem decomposes over output channels. With $R_{i,h}=O^{\mathrm{full}}_{i,h}-V_{T,i,h}$, the coefficient for channel $c$ is
\begin{equation}
    r_{h,c}^{\star}=
    \frac{\sum_{i\in\mathcal{I}_{48}}\widehat L_{i,h,c}R_{i,h,c}}
    {\sum_{i\in\mathcal{I}_{48}}\widehat L_{i,h,c}^{2}+\epsilon}.
    \label{eq:supp_gate_fit}
\end{equation}
The fitted $r_h^{\star}$ initializes the gate of the corresponding AXEL head.

\paragraph{SFT.}
Starting from this initialization, we fine-tune the resulting model, including the feed-forward MLP layers. We use AdamW with a global batch size of 32 and a learning rate of $1\times10^{-5}$. Training uses BF16 mixed precision and runs for 4096 iterations.

\paragraph{SRD.}
SRD fine-tunes all model parameters on the same video dataset as SFT. For each training sample, we draw the rollout length $K$ uniformly from $\{1,2,3\}$, so each length is selected with probability $1/3$. It uses the same optimizer, global batch size, learning rate, and precision as SFT, and runs for 2048 iterations.

\paragraph{DMD2.}
We distill the model with DMD2 using the three timesteps $[1000,757,522]$. The fake-score and teacher networks retain the original full-attention architecture. We perform five fake-score updates for each student update. We use a global batch size of 128 and a learning rate of $2\times10^{-6}$. Training uses prompts from VidProM and runs for 4096 iterations.

\paragraph{Evaluation.}
We evaluate generation quality on all 16 dimensions of VBench. For each original text prompt without prompt augmentation, we generate videos with five random seeds and report the VBench scores averaged over these seeds. All compared methods use the same seed set, decoding settings, and scoring code. We measure latency on one H800 GPU.

\section{Algorithmic Details}
\label{sec:supp_algorithms}

\subsection{AXEL Forward Pass}

Algorithm~\ref{alg:supp_axel_method} summarizes the computation of one AXEL attention layer. WHT propagates the value stream sequentially along the width, height, and temporal axes. The Centered Linear branch forms a global statistic from the original values and adds its gated, normalized readout to the WHT output.

\begin{algorithm}[H]
    \caption{AXEL attention forward pass.}
    \label{alg:supp_axel_method}
    \small
    \begin{algorithmic}[1]
        \Require Rotary-encoded $Q,K\in\mathbb{R}^{N\times G\times d}$; initial value $V_0$; gate $r$
        \State $V_W\gets\Call{AxisAttention}{Q,K,V_0,W}$
        \State $V_H\gets\Call{AxisAttention}{Q,K,V_W,H}$
        \State $V_T\gets\Call{AxisAttention}{Q,K,V_H,T}$
        \State $\mu_K\gets\Call{MeanTokens}{K}$; $\Sigma_V\gets\Call{SumTokens}{V_0}$
        \State $S\gets K^\top V_0-\mu_K^\top\Sigma_V$
        \State $L\gets QS$
        \State $O\gets V_T+r\odot\Call{RMSNormHead}{L}$
        \State \Return $O$
    \end{algorithmic}
\end{algorithm}

\subsection{Short-Rollout Distillation}

The initial noise level sampled by SRD need not lie on the default 50-step inference schedule. The first rollout step moves the noised data latent to the nearest schedule time in the denoising direction, and the remaining steps follow that schedule. The rollout is gradient-free. The frozen full-attention teacher supervises the student at the endpoint and at one randomly selected predecessor state.

\begin{algorithm}[H]
    \caption{One SRD training iteration.}
    \label{alg:supp_srd}
    \small
    \begin{algorithmic}[1]
        \Require Data latent $z_0$ and condition $c$; student $\mathbf{v}_\theta$; frozen teacher $\mathbf{v}^{t}$; 50-step schedule $\mathcal{T}$
        \State Sample noise level $t$ and noise $\epsilon$
        \State $z^{s}_0\gets\Call{AddNoise}{z_0,t,\epsilon}$; $t_0\gets t$
        \State Sample $K\sim\operatorname{Uniform}\{1,2,3\}$
        \State $(t_1,\ldots,t_K)\gets\Call{NextScheduleTimes}{t,\mathcal{T},K}$
        \Statex \textbf{gradient-free rollout:}
        \For{$j=0,\ldots,K-1$}
            \State $z^{s}_{j+1}\gets z^{s}_j+(t_{j+1}-t_j)\mathbf{v}_\theta(z^{s}_j,t_j\mid c)$
        \EndFor
        \State Sample $p\sim\operatorname{Uniform}\{0,\ldots,K-1\}$
        \State $\displaystyle \mathcal{L}_{\mathrm{SRD}}\gets\frac{1}{2}\sum_{j\in\{p,K\}}\left\|\mathbf{v}_\theta(z^{s}_j,t_j\mid c)-\operatorname{sg}\!\left[\mathbf{v}^{t}(z^{s}_j,t_j\mid c)\right]\right\|_2^2$
        \State Update all student parameters $\theta$ using $\mathcal{L}_{\mathrm{SRD}}$
    \end{algorithmic}
\end{algorithm}

\section{Analysis of AXEL}
\label{sec:supp_analysis}

\subsection{Resolution-Agnostic Structure}

AXEL does not introduce fixed windows or predefined token partitions. WHT applies softmax attention over the complete width, height, and temporal axes of the current latent grid, while the Centered Linear branch aggregates all tokens through $K_c^{\top}V_0$. Changing the input resolution therefore changes the axis lengths but does not alter the connectivity pattern of either branch. AXEL thus introduces no additional resolution-specific boundary, which provides a structural explanation for its resolution-extrapolation behavior.

\subsection{Centered Cross-Statistics}
\label{sec:supp_centered_stats}

Let $K,V_0\in\mathbb{R}^{N\times d}$, and define the token means $\bar{k}=\frac{1}{N}\mathbf{1}^{\top}K$ and $\bar{v}=\frac{1}{N}\mathbf{1}^{\top}V_0$. With $K_c=K-\mathbf{1}\bar{k}$, the global statistic used by the Centered Linear branch satisfies
\begin{equation}
\begin{aligned}
    K_c^{\top}V_0
    &=(K-\mathbf{1}\bar{k})^{\top}V_0 \\
    &=K^{\top}V_0-N\bar{k}^{\top}\bar{v} \\
    &=\sum_{i=1}^{N}(k_i-\bar{k})^{\top}(v_i-\bar{v}).
\end{aligned}
\label{eq:centered_cross_statistics}
\end{equation}
Thus, up to the factor $N$, $K_c^{\top}V_0$ is the empirical cross-covariance between the keys and values. Since $K_c^{\top}\mathbf{1}=0$, it is unchanged by adding a token-shared value offset $c\in\mathbb{R}^{1\times d}$:
\begin{equation}
    K_c^{\top}(V_0+\mathbf{1}c)=K_c^{\top}V_0.
\label{eq:centered_value_invariance}
\end{equation}
The zero-row-sum and rank properties characterize the pre-normalization mixing matrix $M=QK_c^{\top}$ and provide a structural constraint compatible with $A_{\mathrm{full}}-P$.

\subsection{Practical Dimension Scale and Complexity}

For one attention head, WHT costs $\mathcal{O}\!\left(Nd(W+H+T)\right)$ and Centered Linear costs $\mathcal{O}(Nd^2)$. Their combined cost is
\begin{equation}
    \mathcal{O}\!\left(Nd(W+H+T+d)\right),
\end{equation}
compared with $\mathcal{O}(N^2d)$ for full attention. The token-grid dimensions after VAE encoding and patch embedding are listed below.

\begin{table}[H]
    \centering
    \caption*{Practical token-grid dimensions.}
    \scriptsize
    \resizebox{0.60\linewidth}{!}{%
    \begin{tabular}{@{}l@{\hspace{8pt}}c@{\hspace{10pt}}ccccc@{}}
        \toprule
        \textbf{Model} & \textbf{Setting} & $\mathbf{W}$ & $\mathbf{H}$ & $\mathbf{T}$ & $\mathbf{W{+}H{+}T}$ & $\mathbf{d}$ \\
        \midrule
        Wan~2.1-1.3B & $448\times832$, 81f & 52 & 28 & 21 & 101 & 128 \\
        Wan~2.2-5B & $704\times1280$, 121f & 40 & 22 & 31 & 93 & 128 \\
        Wan~2.1-14B & $720\times1280$, 81f & 80 & 45 & 21 & 146 & 128 \\
        \bottomrule
    \end{tabular}%
    }
\end{table}

Across these settings, $W+H+T$ ranges from 93 to 146, while $d=128$ for all three models. The axial-softmax and Centered Linear terms therefore operate at the same practical order of magnitude. For these video configurations, AXEL combines two extremely lightweight branches while retaining near-linear complexity with respect to the token count $N$.

\section{Kernel and Efficiency}
\label{sec:supp_kernel}

The optimized implementation takes projected tensors $Q_0$, $K_0$, and $V_0$ in the layout $[B,T,H,W,G,d]$, with $d=128$. Algorithm~\ref{alg:supp_axel_forward} summarizes the two-stream schedule. The width axis is contiguous and uses FlashAttention-2, while stride-aware Triton kernels process the height and temporal axes without explicit transposes. The Centered Linear branch forms its global statistic without materializing the centered keys.

\begin{algorithm}[H]
    \caption{Fused two-stream AXEL kernel schedule.}
    \label{alg:supp_axel_forward}
    \small
    \begin{algorithmic}[1]
        \Require Projected $Q_0,K_0,V_0\in\mathbb{R}^{B\times T\times H\times W\times G\times d}$; gate $r$
        \State $Q,K\gets\Call{FusedQKNormRoPE}{Q_0,K_0}$ \Comment{main stream}
        \State $e_{\mathrm{ready}}\gets\Call{RecordEvent}{}$
        \Statex \textbf{linear stream:}
        \State \Call{WaitEvent}{$e_{\mathrm{ready}}$}
        \State $\mu_K\gets\Call{MeanTokens}{K}$; $\Sigma_V\gets\Call{SumTokens}{V_0}$
        \State $S\gets K^{\top}V_0-\mu_K^{\top}\Sigma_V$
        \State $e_{\mathrm{linear}}\gets\Call{RecordEvent}{}$
        \Statex \textbf{main stream:}
        \State $(Q_W,K_W,V_W^0)\gets\Call{WidthView}{Q,K,V_0}$
        \State $V_W\gets\Call{FA2}{Q_W,K_W,V_W^0}$
        \State $V_H\gets\Call{StridedAxisAttn}{Q,K,V_W,H}$
        \State $V_T\gets\Call{StridedAxisAttn}{Q,K,V_H,T}$
        \State \Call{WaitEvent}{$e_{\mathrm{linear}}$}
        \State $O\gets\Call{FusedLinearReadout}{Q,S,V_T,r}$
        \State \Return $O$
    \end{algorithmic}
\end{algorithm}

We measure attention latency separately from end-to-end denoising latency. Dense-equivalent throughput is
\begin{equation}
    \text{Effective TFLOPS}=\frac{F_{\mathrm{dense}}}{\tau_{\mathrm{attn}}},
\end{equation}
where $F_{\mathrm{dense}}$ is the full-attention FLOP count at the same shape. The full model uses 50 denoising steps and 100 NFEs. Distilled models use three CFG-free steps and three NFEs.

\section{Additional Quantitative Results}
\label{sec:supp_quantitative}

Table~\ref{tab:supp_vbench_full} reports fine-grained VBench results for the evaluated full-attention and efficient-attention methods across Wan~2.1-1.3B, Wan~2.2-5B, and Wan~2.1-14B. It provides the complete metric breakdown corresponding to the aggregate comparison in Table~1 of the main paper.

\section{Qualitative Results}
\label{sec:supp_qualitative}

Figures~\ref{fig:supp_13b_1}--\ref{fig:supp_13b_4} show four prompts on Wan~2.1-1.3B at $448\times832\times81$. Each figure compares Full Attention with 50 sampling steps against SLA, SQuad, and AXEL with three sampling steps.

Figures~\ref{fig:supp_5b_1}--\ref{fig:supp_5b_6} show six prompts on Wan~2.2-5B at $704\times1280\times121$, and Figures~\ref{fig:supp_14b_1}--\ref{fig:supp_14b_6} show six prompts on Wan~2.1-14B at $480\times832\times81$. Each figure compares the original full-attention model with 50 sampling steps against DMD and AXEL with three sampling steps.

\section{Resolution Extrapolation}
\label{sec:supp_resolution_visual}

\begin{figure}[H]
    \centering
    \scalebox{0.95}{%
        \qualimagethree
            {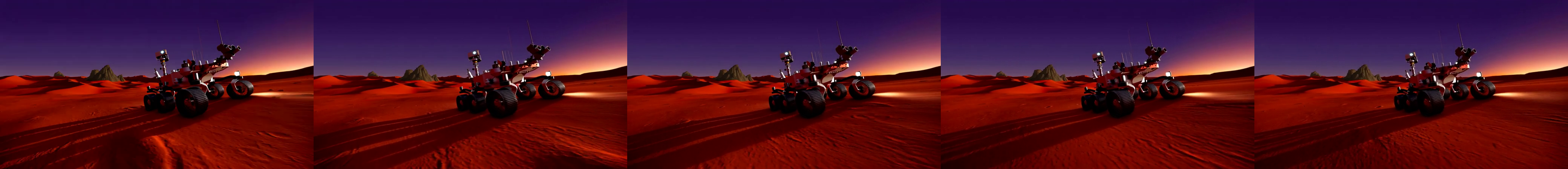}
            {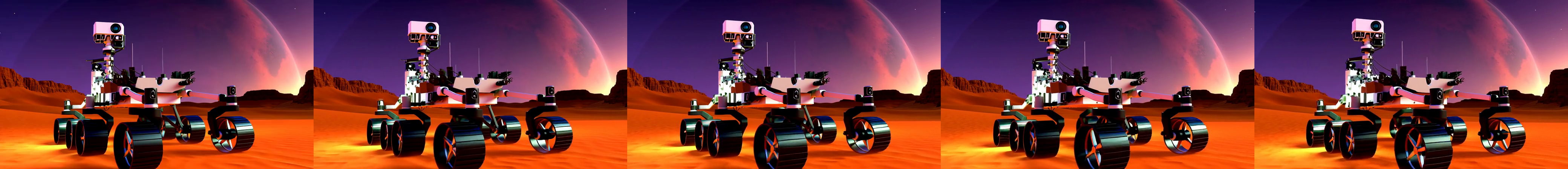}
            {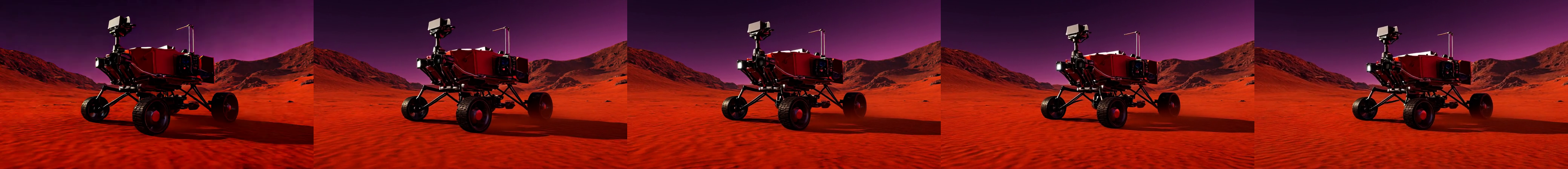}%
    }
    \caption{Resolution extrapolation on Wan~2.1-14B at $448\times832\times81$ for the input prompt \emph{A Mars rover moving on Mars}.}
    \label{fig:supp_resolution_448}
\end{figure}

\begin{figure}[H]
    \centering
    \scalebox{0.95}{%
        \qualimagethree
            {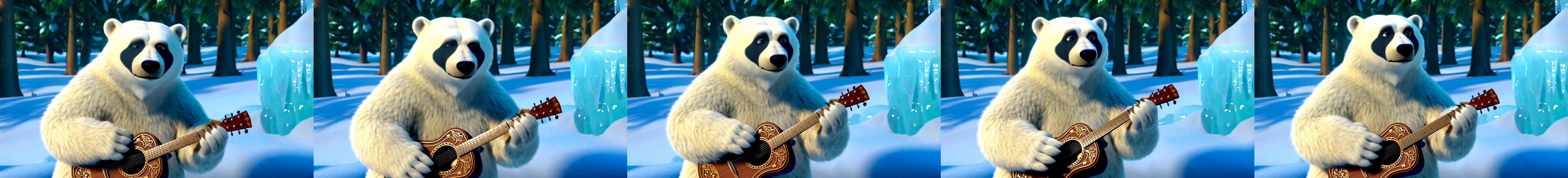}
            {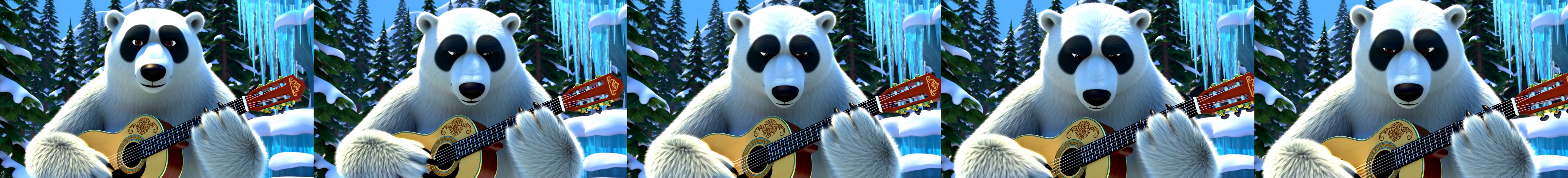}
            {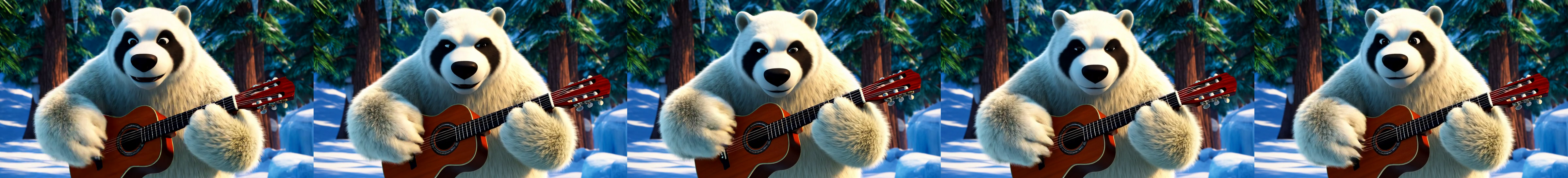}%
    }
    \caption{Resolution extrapolation on Wan~2.1-14B at $544\times960\times81$ for the input prompt \emph{A polar bear is playing guitar}.}
    \label{fig:supp_resolution_544}
\end{figure}

\begin{figure}[H]
    \centering
    \scalebox{0.95}{%
        \qualimagethree
            {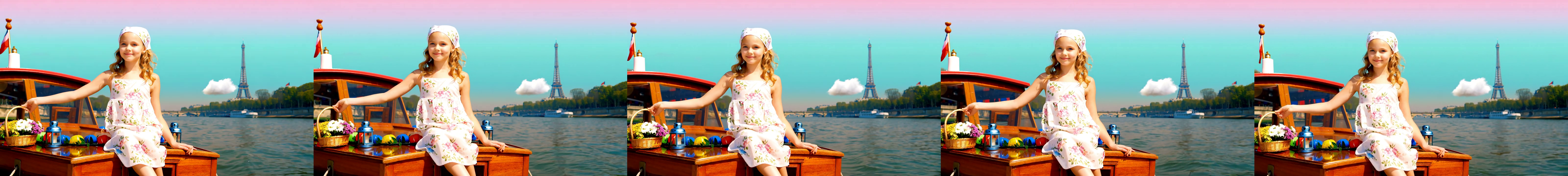}
            {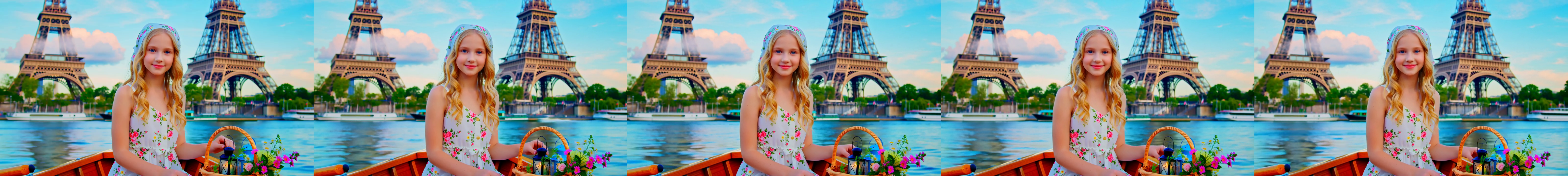}
            {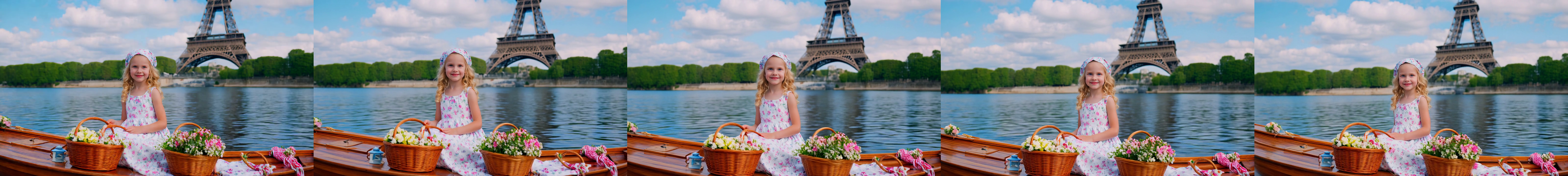}%
    }
    \caption{Resolution extrapolation on Wan~2.1-14B at $720\times1280\times81$ for the input prompt \emph{A boat sailing leisurely along the Seine River with the Eiffel Tower in the background, zoom out}.}
    \label{fig:supp_resolution_720}
\end{figure}

Table~\ref{tab:supp_resolution_full} reports the complete VBench breakdown at all four evaluated resolutions. Figures~\ref{fig:supp_resolution_448}--\ref{fig:supp_resolution_720} visualize Wan~2.1-14B at $448\times832$, $544\times960$, and $720\times1280$, respectively. Each figure uses one matched prompt and compares the original full-attention model with 50-step sampling, the full-attention DMD model with three-step sampling, and AXEL with three-step sampling. All methods use matched initial noise. The full-attention DMD model and AXEL are both distilled at $480\times832$, and each setting generates 81-frame videos.

\clearpage
\noindent
\begin{minipage}{\textwidth}
    \centering
    \definecolor{AXELSuppTableHeader}{HTML}{FFFFFF}
    \definecolor{AXELSuppTableHighlight}{HTML}{E4F2FE}
    \definecolor{AXELSuppTableReference}{HTML}{F2F2F2}
    \definecolor{AXELSuppTableRule}{HTML}{000000}
    \captionsetup{hypcap=false}
    \captionof{table}{Fine-grained VBench results across the three model scales. The upper panel reports Total, Quality, and the seven quality dimensions. The lower panel reports Semantic and the nine semantic dimensions. Full-attention references are shaded gray, and AXEL rows are shaded blue.}
    \label{tab:supp_vbench_full}
    \fontsize{7}{8.5}\selectfont
    \textbf{(a) Overall and quality dimensions}\par\vspace{1pt}
    \begin{tblr}{
        width=\textwidth,
        colspec={Q[c,m,wd=1.05cm] Q[l,m,wd=1.35cm] *{9}{X[c,m]}},
        colsep=1.4pt,
        rows={rowsep=0.5pt},
        row{1}={bg=AXELSuppTableHeader,font=\bfseries},
        cell{2,9,12}{1}={font=\bfseries},
        cell{2,9,12}{2-11}={fg=black,bg=AXELSuppTableReference},
        cell{8,11,14}{2-11}={bg=AXELSuppTableHighlight},
        cell{8,11,14}{2}={font=\bfseries},
        hline{1,15}={1pt,AXELSuppTableRule},
        hline{2,9,12}={0.6pt,AXELSuppTableRule}
    }
        Model & Method & {Total\ $\uparrow$} & {Quality\ $\uparrow$}
        & {Subject\ consist. $\uparrow$} & {Background\ consist. $\uparrow$}
        & {Temporal\ flickering $\uparrow$} & {Motion\ smoothness $\uparrow$}
        & {Dynamic\ degree $\uparrow$} & {Aesthetic\ quality $\uparrow$}
        & {Imaging\ quality $\uparrow$} \\

        \SetCell[r=7]{c,m} {\textbf{Wan 2.1}\\1.3B}
        & Full  & 82.60 & 84.93 & 92.46 & 96.93 & 99.63 & 98.46 & 70.83 & 67.45 & 67.58 \\
        & DMD   & 82.59 & 85.05 & 97.25 & 96.23 & 99.09 & 98.79 & 58.33 & 68.31 & 69.41 \\
        & VSA   & 82.71 & 85.19 & 95.88 & 96.10 & 99.07 & 98.75 & 63.89 & 68.64 & 69.16 \\
        & SLA   & 82.94 & 85.33 & 96.61 & 96.06 & 99.25 & 98.72 & 61.11 & 69.41 & 69.56 \\
        & SQuad & 82.47 & 85.35 & 97.19 & 96.34 & 99.29 & 98.81 & 59.72 & 68.52 & 69.76 \\
        & STA   & 82.27 & 85.38 & 95.59 & 95.65 & 99.07 & 98.46 & 77.78 & 66.78 & 67.28 \\
        & AXEL  & 82.98 & 85.58 & 96.83 & 96.54 & 99.45 & 98.64 & 68.06 & 67.47 & 68.44 \\

        \SetCell[r=3]{c,m} {\textbf{Wan 2.2}\\5B}
        & Full & 83.95 & 85.52 & 95.22 & 97.69 & 99.68 & 99.08 & 63.89 & 67.92 & 67.89 \\
        & DMD  & 83.20 & 85.41 & 95.46 & 95.92 & 96.88 & 98.19 & 79.17 & 67.98 & 72.19 \\
        & AXEL & 83.63 & 85.57 & 96.45 & 97.46 & 99.47 & 98.69 & 58.33 & 68.64 & 71.07 \\

        \SetCell[r=3]{c,m} {\textbf{Wan 2.1}\\14B}
        & Full & 83.00 & 84.96 & 95.78 & 97.22 & 99.48 & 98.76 & 66.67 & 66.85 & 65.57 \\
        & DMD  & 82.54 & 85.17 & 96.95 & 96.49 & 99.12 & 98.74 & 62.50 & 68.09 & 68.41 \\
        & AXEL & 83.26 & 85.33 & 97.05 & 96.72 & 99.27 & 98.85 & 63.89 & 67.92 & 67.72 \\
    \end{tblr}

    \vspace{2pt}
    \textbf{(b) Semantic dimensions}\par\vspace{1pt}
    \begin{tblr}{
        width=\textwidth,
        colspec={Q[c,m,wd=1.05cm] Q[l,m,wd=1.35cm] *{10}{X[c,m]}},
        colsep=1.2pt,
        rows={rowsep=0.5pt},
        row{1}={bg=AXELSuppTableHeader,font=\bfseries},
        cell{2,9,12}{1}={font=\bfseries},
        cell{2,9,12}{2-12}={fg=black,bg=AXELSuppTableReference},
        cell{8,11,14}{2-12}={bg=AXELSuppTableHighlight},
        cell{8,11,14}{2}={font=\bfseries},
        hline{1,15}={1pt,AXELSuppTableRule},
        hline{2,9,12}={0.6pt,AXELSuppTableRule}
    }
        Model & Method & {Semantic\ $\uparrow$} & {Object\ class $\uparrow$}
        & {Multiple\ objects $\uparrow$} & {Human\ action $\uparrow$}
        & Color $\uparrow$ & {Spatial\ relation $\uparrow$} & Scene $\uparrow$
        & {Appearance\ style $\uparrow$} & {Temporal\ style $\uparrow$}
        & {Overall\ consist. $\uparrow$} \\

        \SetCell[r=7]{c,m} {\textbf{Wan 2.1}\\1.3B}
        & Full  & 73.27 & 89.24 & 68.29 & 93.00 & 79.47 & 68.86 & 42.88 & 22.19 & 22.66 & 24.94 \\
        & DMD   & 72.75 & 86.08 & 74.09 & 92.00 & 83.35 & 62.41 & 45.49 & 20.86 & 21.92 & 24.85 \\
        & VSA   & 72.82 & 89.24 & 73.27 & 91.00 & 78.11 & 69.20 & 44.55 & 20.47 & 22.04 & 24.82 \\
        & SLA   & 73.38 & 88.84 & 71.49 & 90.00 & 84.49 & 73.67 & 41.57 & 20.52 & 22.33 & 24.83 \\
        & SQuad & 70.96 & 86.79 & 73.86 & 89.00 & 77.91 & 66.73 & 37.14 & 20.38 & 22.03 & 24.54 \\
        & STA   & 69.83 & 87.34 & 66.46 & 92.00 & 77.92 & 63.18 & 36.77 & 19.99 & 21.55 & 24.65 \\
        & AXEL  & 72.61 & 89.32 & 73.09 & 92.00 & 79.49 & 70.86 & 40.55 & 20.22 & 22.01 & 24.83 \\

        \SetCell[r=3]{c,m} {\textbf{Wan 2.2}\\5B}
        & Full & 77.66 & 87.58 & 79.19 & 95.00 & 89.57 & 80.57 & 42.73 & 22.76 & 23.42 & 25.85 \\
        & DMD  & 74.37 & 88.21 & 67.45 & 92.00 & 80.96 & 76.80 & 44.84 & 21.92 & 22.98 & 25.31 \\
        & AXEL & 75.85 & 89.40 & 74.77 & 95.00 & 84.50 & 74.50 & 43.46 & 22.90 & 22.56 & 25.29 \\

        \SetCell[r=3]{c,m} {\textbf{Wan 2.1}\\14B}
        & Full & 75.13 & 90.27 & 76.22 & 90.00 & 83.10 & 73.02 & 38.66 & 23.53 & 23.16 & 25.69 \\
        & DMD  & 72.04 & 86.00 & 72.41 & 91.00 & 77.26 & 68.62 & 36.34 & 22.71 & 22.35 & 24.76 \\
        & AXEL & 74.98 & 90.03 & 76.14 & 93.00 & 82.47 & 76.03 & 41.35 & 22.33 & 22.12 & 24.73 \\
    \end{tblr}

    \vspace{5pt}
    \captionof{table}{Complete VBench breakdown for resolution extrapolation on Wan~2.1-14B at 448p, 480p, 544p, and 720p. All settings use 81-frame, three-step CFG-free generation. Parentheses report Total changes from 480p.}
    \label{tab:supp_resolution_full}
    \fontsize{7}{8.5}\selectfont
    \textbf{(a) Overall and quality dimensions}\par\vspace{1pt}
    \begin{tblr}{
        width=\textwidth,
        colspec={Q[c,m,wd=1.35cm] Q[l,m,wd=1.00cm] Q[c,m,wd=1.55cm] *{8}{X[c,m]}},
        colsep=1.4pt,
        rows={rowsep=0.5pt},
        row{1}={font=\bfseries},
        cell{2,4,6,8}{2-11}={fg=black,bg=AXELSuppTableReference},
        cell{3,5,7,9}{2-11}={bg=AXELSuppTableHighlight},
        cell{3,5,7,9}{2}={font=\bfseries},
        hline{1,10}={1pt,AXELSuppTableRule},
        hline{2,4,6,8}={0.6pt,AXELSuppTableRule}
    }
        Resolution & Method & {Total\ $\uparrow$} & {Quality\ $\uparrow$}
        & {Subject\ consist. $\uparrow$} & {Background\ consist. $\uparrow$}
        & {Temporal\ flickering $\uparrow$} & {Motion\ smoothness $\uparrow$}
        & {Dynamic\ degree $\uparrow$} & {Aesthetic\ quality $\uparrow$}
        & {Imaging\ quality $\uparrow$} \\
        \SetCell[r=2]{c,m} 448p
        & DMD  & \mbox{82.17 ($-0.37$)} & 85.08 & 97.02 & 96.56 & 99.07 & 98.59 & 62.50 & 68.51 & 67.91 \\
        & AXEL & \mbox{83.30 ($+0.04$)} & 85.76 & 97.71 & 97.13 & 99.33 & 98.83 & 63.11 & 69.41 & 68.00 \\
        \SetCell[r=2]{c,m} 480p
        & DMD  & \mbox{82.54 ($+0.00$)} & 85.17 & 96.95 & 96.49 & 99.12 & 98.74 & 62.50 & 68.09 & 68.41 \\
        & AXEL & \mbox{83.26 ($+0.00$)} & 85.33 & 97.05 & 96.72 & 99.27 & 98.85 & 63.89 & 67.92 & 67.72 \\
        \SetCell[r=2]{c,m} 544p
        & DMD  & \mbox{82.84 ($+0.30$)} & 85.41 & 96.37 & 96.81 & 99.01 & 98.42 & 65.28 & 69.06 & 69.26 \\
        & AXEL & \mbox{83.74 ($+0.48$)} & 85.95 & 97.18 & 97.26 & 99.28 & 98.55 & 63.89 & 70.63 & 69.16 \\
        \SetCell[r=2]{c,m} 720p
        & DMD  & \mbox{82.11 ($-0.43$)} & 84.76 & 96.30 & 97.02 & 99.14 & 98.63 & 54.17 & 68.26 & 70.15 \\
        & AXEL & \mbox{82.97 ($-0.29$)} & 85.12 & 96.89 & 97.02 & 99.28 & 98.79 & 58.03 & 68.95 & 68.24 \\
    \end{tblr}

    \vspace{2pt}
    \textbf{(b) Semantic dimensions}\par\vspace{1pt}
    \begin{tblr}{
        width=\textwidth,
        colspec={Q[c,m,wd=1.35cm] Q[l,m,wd=1.00cm] *{10}{X[c,m]}},
        colsep=1.2pt,
        rows={rowsep=0.5pt},
        row{1}={font=\bfseries},
        cell{2,4,6,8}{2-12}={fg=black,bg=AXELSuppTableReference},
        cell{3,5,7,9}{2-12}={bg=AXELSuppTableHighlight},
        cell{3,5,7,9}{2}={font=\bfseries},
        hline{1,10}={1pt,AXELSuppTableRule},
        hline{2,4,6,8}={0.6pt,AXELSuppTableRule}
    }
        Resolution & Method & {Semantic\ $\uparrow$} & {Object\ class $\uparrow$}
        & {Multiple\ objects $\uparrow$} & {Human\ action $\uparrow$}
        & Color $\uparrow$ & {Spatial\ relation $\uparrow$} & Scene $\uparrow$
        & {Appearance\ style $\uparrow$} & {Temporal\ style $\uparrow$}
        & {Overall\ consist. $\uparrow$} \\
        \SetCell[r=2]{c,m} 448p
        & DMD  & 70.51 & 85.28 & 67.61 & 91.00 & 72.16 & 65.13 & 38.08 & 22.35 & 22.29 & 24.61 \\
        & AXEL & 73.48 & 91.30 & 73.17 & 92.00 & 81.23 & 70.67 & 38.66 & 22.00 & 22.12 & 24.80 \\
        \SetCell[r=2]{c,m} 480p
        & DMD  & 72.04 & 86.00 & 72.41 & 91.00 & 77.26 & 68.62 & 36.34 & 22.71 & 22.35 & 24.76 \\
        & AXEL & 74.98 & 90.03 & 76.14 & 93.00 & 82.47 & 76.03 & 41.35 & 22.33 & 22.12 & 24.73 \\
        \SetCell[r=2]{c,m} 544p
        & DMD  & 72.57 & 87.58 & 70.96 & 91.00 & 75.51 & 71.23 & 39.68 & 22.77 & 22.23 & 24.70 \\
        & AXEL & 74.90 & 89.79 & 75.15 & 95.00 & 80.98 & 75.59 & 39.83 & 22.90 & 22.19 & 24.77 \\
        \SetCell[r=2]{c,m} 720p
        & DMD  & 71.50 & 80.30 & 68.29 & 93.00 & 74.57 & 66.82 & 40.62 & 23.28 & 22.43 & 24.74 \\
        & AXEL & 74.34 & 87.03 & 71.27 & 93.00 & 81.38 & 77.71 & 40.04 & 23.19 & 22.20 & 24.70 \\
    \end{tblr}
\end{minipage}

\clearpage

\raggedbottom
\setlength{\intextsep}{7pt}
\captionsetup[figure]{font=small,skip=5pt}

\vspace*{\fill}

\onepthreecomparison{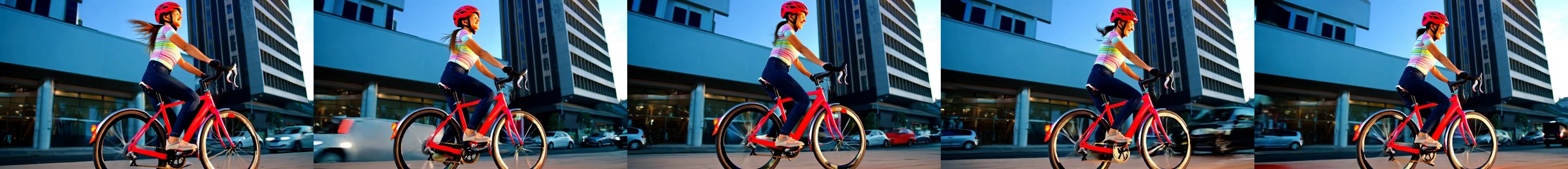}{1}{a red bicycle}

\vspace{0.8cm}

\onepthreecomparison{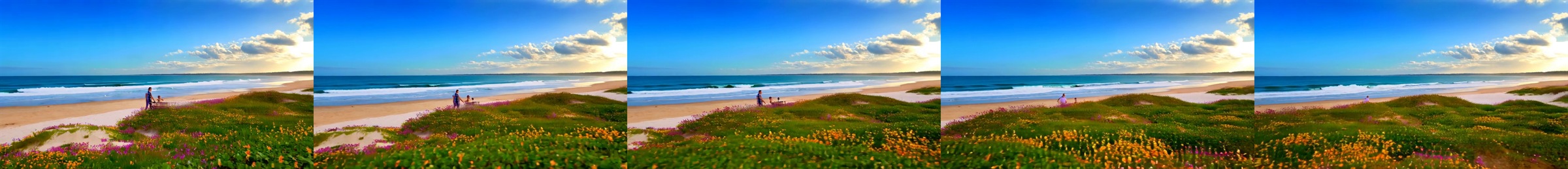}{2}{A beautiful coastal beach in spring, waves lapping on sand, featuring a steady and smooth perspective}

\vspace*{\fill}

\clearpage

\vspace*{\fill}

\onepthreecomparison{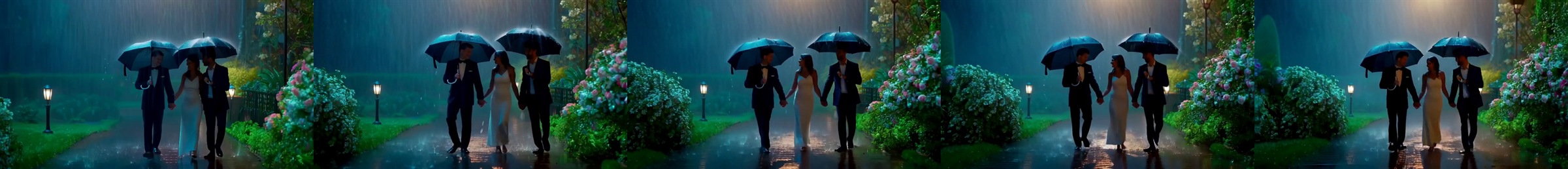}{3}{A couple in formal evening wear going home get caught in a heavy downpour with umbrellas, in super slow motion}

\vspace{0.8cm}

\onepthreecomparison{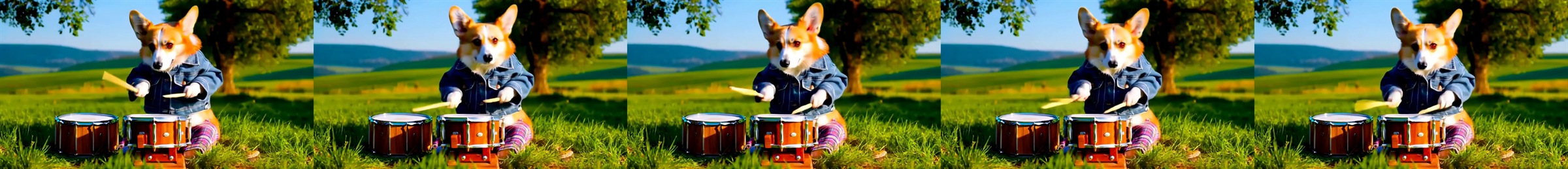}{4}{A corgi is playing drum kit}

\vspace*{\fill}

\clearpage

\vspace*{\fill}

\fivebcomparison{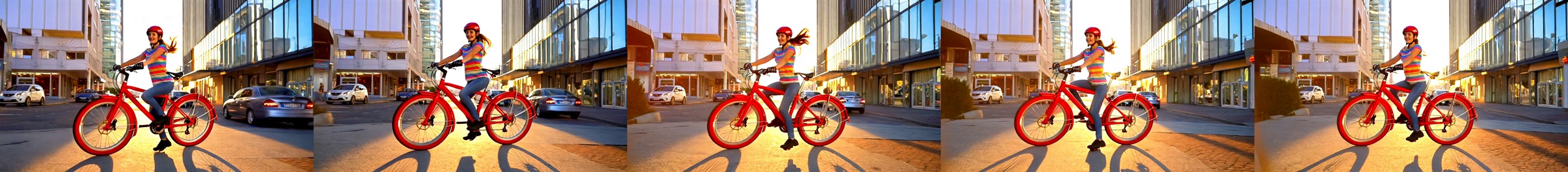}{1}{a red bicycle}
\vspace{0.35cm}
\fivebcomparison{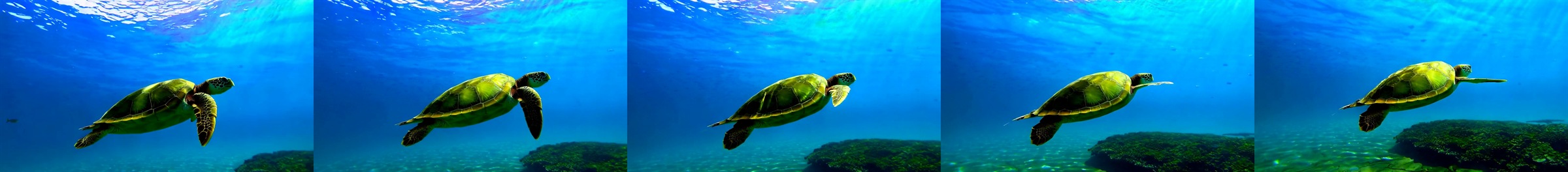}{2}{Turtle swimming in ocean}
\vspace{0.35cm}
\fivebcomparison{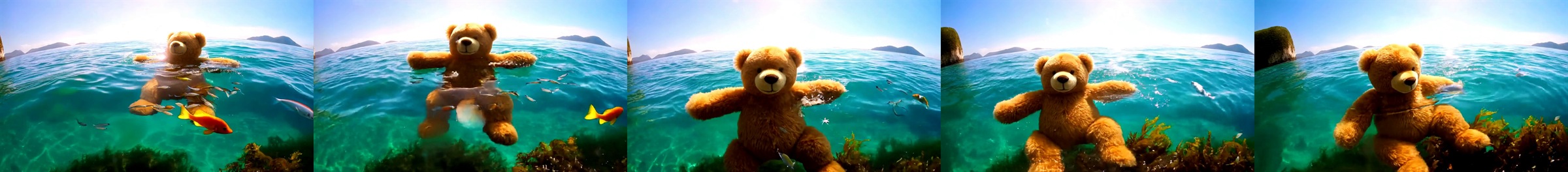}{3}{a teddy bear is swimming in the ocean}

\vspace*{\fill}

\clearpage

\vspace*{\fill}

\fivebcomparison{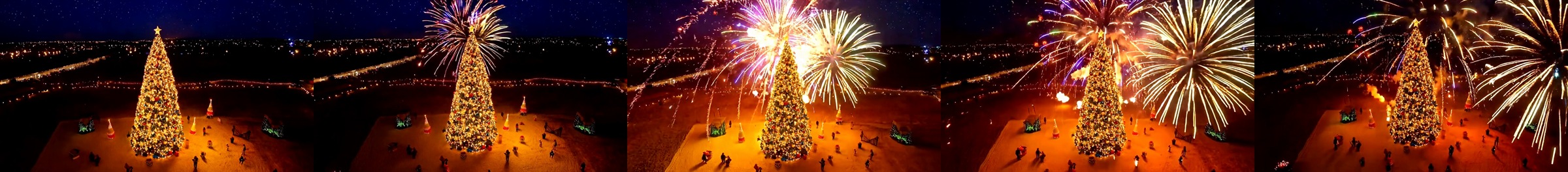}{4}{A drone view of celebration with Christmas tree and fireworks, starry sky - background}
\vspace{0.35cm}
\fivebcomparison{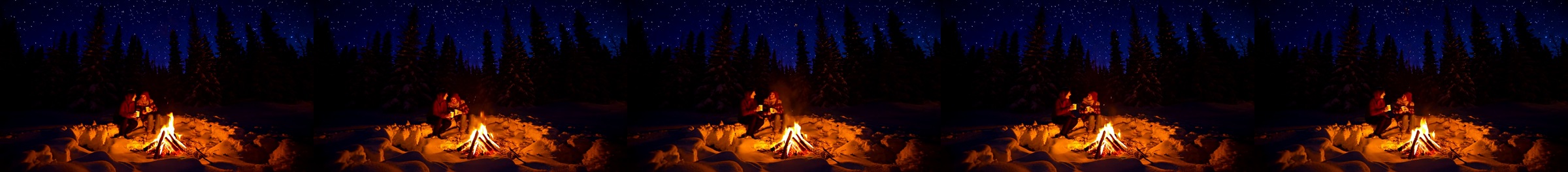}{5}{Campfire at night in a snowy forest with starry sky in the background}
\vspace{0.35cm}
\fivebcomparison{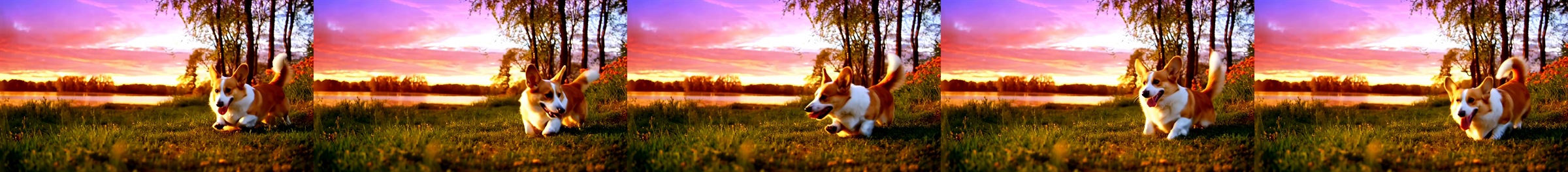}{6}{A cute happy Corgi playing in park, sunset}

\vspace*{\fill}

\clearpage

\vspace*{\fill}

\fourteenbcomparison{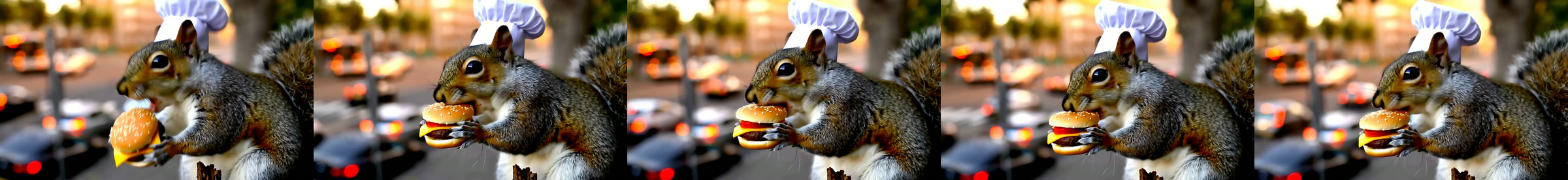}{1}{A squirrel eating a burger}
\vspace{0.20cm}
\fourteenbcomparison{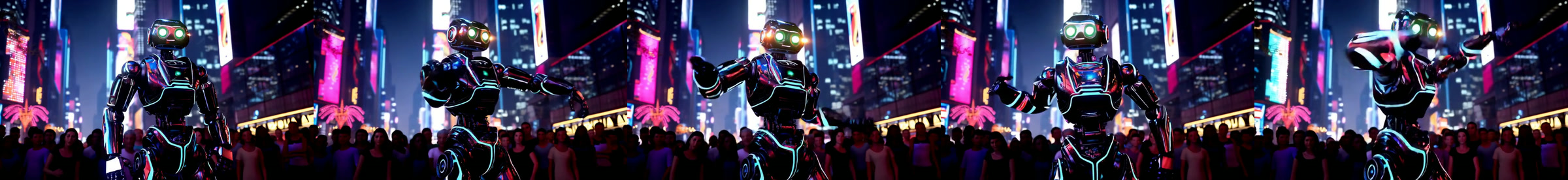}{2}{Robot dancing in Times Square}
\vspace{0.20cm}
\fourteenbcomparison{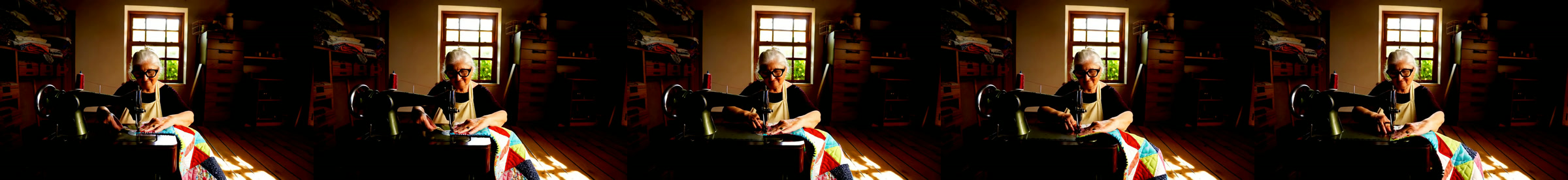}{3}{Sewing machine, old sewing machine working}

\vspace*{\fill}

\clearpage

\vspace*{\fill}

\fourteenbcomparison{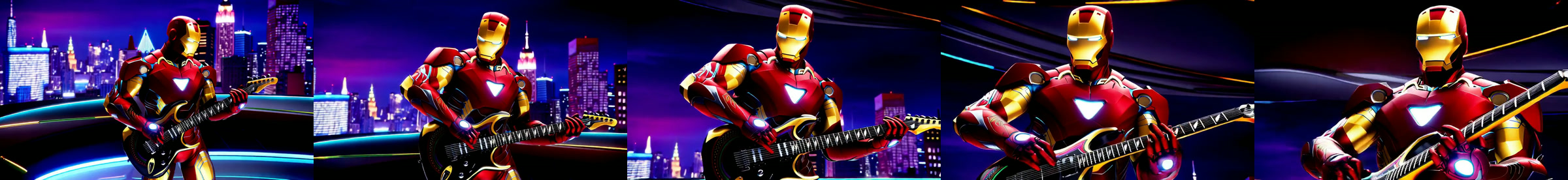}{4}{An Iron man is playing the electronic guitar, high electronic guitar}
\vspace{0.20cm}
\fourteenbcomparison{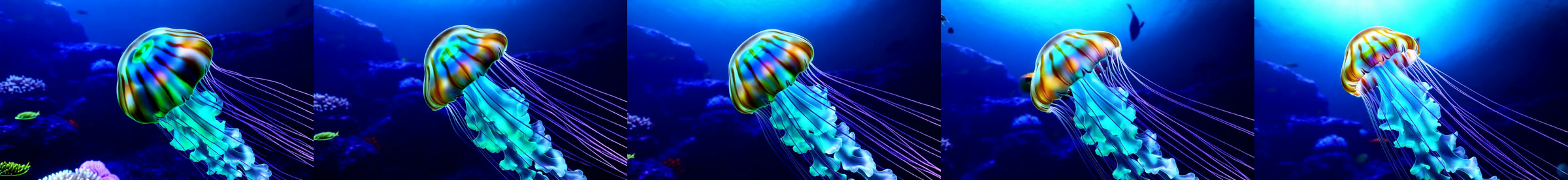}{5}{A jellyfish floating through the ocean, with bioluminescent tentacles}
\vspace{0.20cm}
\fourteenbcomparison{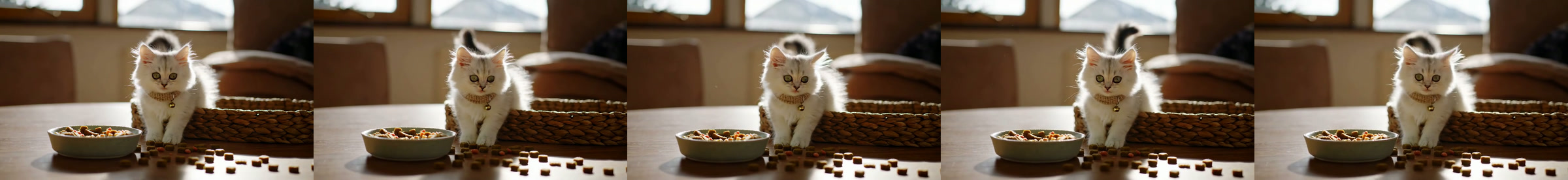}{6}{A cat eating food out of a bowl}

\vspace*{\fill}

\clearpage

\vspace{0.45cm}

\vspace{0.45cm}

